%% file: main.tex
\documentclass[10pt,twocolumn,letterpaper]{article}
\usepackage[pagenumbers]{cvpr}
\input{preamble}

\definecolor{cvprblue}{rgb}{0.21,0.49,0.74}
\usepackage[breaklinks,colorlinks,allcolors=cvprblue]{hyperref}
\usepackage{colortbl}
\usepackage{multirow}
\usepackage{tabularx}
\usepackage{bibunits}
\defaultbibliographystyle{ieeenat_fullname}
\defaultbibliography{main}

\def\confName{CVPR}
\def\confYear{2027}

\title{Adaptive Token Selection via Dynamic Routing Tree for Video Large Language Models}

\author{%
  Yixin Li\textsuperscript{1,2},\quad
  Yue Wu\textsuperscript{1,2},\quad
 Shuhui Wang\textsuperscript{1\textdagger},\quad
  Qingming Huang\textsuperscript{1,2}\\[3pt]
  {\normalsize \textsuperscript{1}State Key Lab. of AI Safety, Institute of Computing Technology, Chinese Academy of Sciences}\\
  {\normalsize \textsuperscript{2}University of the Chinese Academy of Sciences}\\[2pt]
  {\small\texttt{liyixin25@mails.ucas.ac.cn, wangshuhui@ict.ac.cn}}
}

\begin{document}
\maketitle
\begingroup
  \renewcommand{\thefootnote}{\textdagger}
  \footnotetext[1]{Corresponding author.}
\endgroup

\begin{bibunit}[ieeenat_fullname]

\input{fig/teaser}
    \input{sec/0_abstract}    
    \input{sec/1_intro}
    \input{sec/2_related_work}

    \input{sec/3_method}
    \input{sec/4_experiment}

    \input{sec/5_conclusion}
    \input{sec/llm_usage}
    {
        \small
        \putbib[main]
    }
\end{bibunit}



\raggedbottom

\begin{bibunit}[ieeenat_fullname]
    \input{sec/X_suppl}
    \clearpage
    {%
        \small
        \enlargethispage{32\baselineskip}%
        \putbib[appendix]%
    }
\end{bibunit}

\end{document}

%% file: preamble.tex
\newsavebox{\qualPanelBox}

\usepackage{cuted} 

\usepackage{currfile} 

\usepackage{caption} 



%% file: fig/teaser.tex
\begin{strip}
  \centering
\vspace*{-45pt}
  {%
    \renewcommand{\arraystretch}{0}%

    \newcommand{\RetentionPanel}[2]{%
      \begin{minipage}[t]{0.47\linewidth}
        \vspace{0pt}%
        \centering
        \includegraphics[
          width=\linewidth,
          height=0.54\linewidth,
          keepaspectratio
        ]{#1}\par
        \vspace{1pt}
        {\scriptsize\bfseries #2\par}
      \end{minipage}%
    }

    \begin{tabular}{@{}c@{\hspace{0.02\linewidth}}c@{}}
      \begin{minipage}[t]{0.55\linewidth}
        \vspace{0pt}%
        \centering

        {\footnotesize
          \setlength{\fboxsep}{1pt}%
          \textbf{Query:} What is the
          \colorbox{orange!30}{\textbf{color of the hook}}?\enspace
          \mbox{A.~Purple}\enspace
          \mbox{B.~Red~\textcolor[RGB]{0,204,0}{$\checkmark$}}\enspace
          \mbox{C.~Blue}\enspace
          \mbox{D.~Orange}\par
        }
        \vspace{4pt}

        \includegraphics[width=0.32\linewidth]{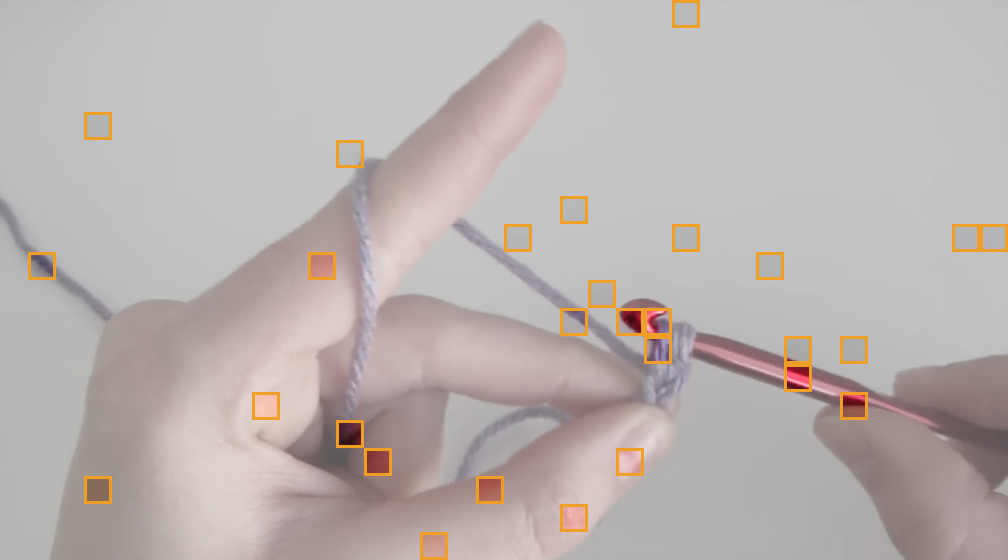}\hfill
        \includegraphics[width=0.32\linewidth]{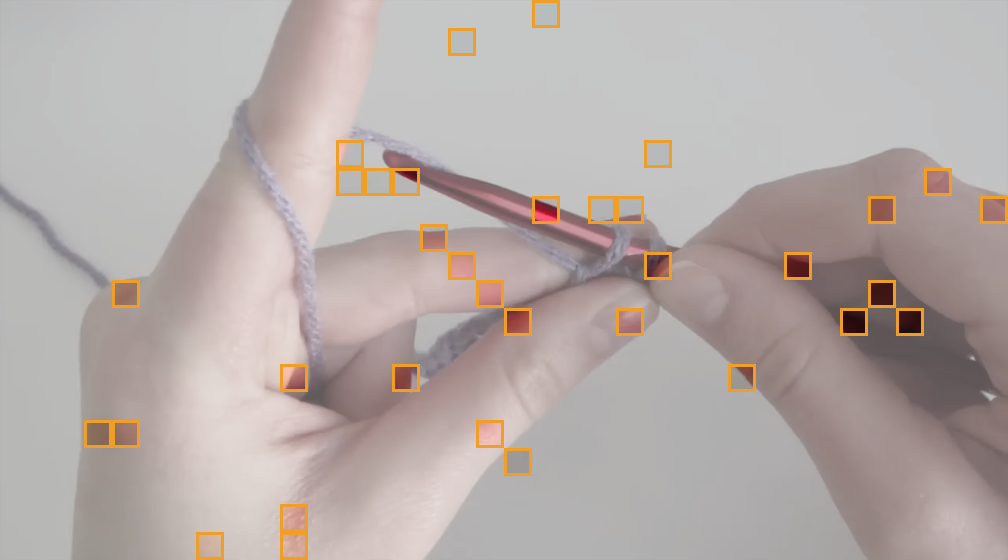}\hfill
        \includegraphics[width=0.32\linewidth]{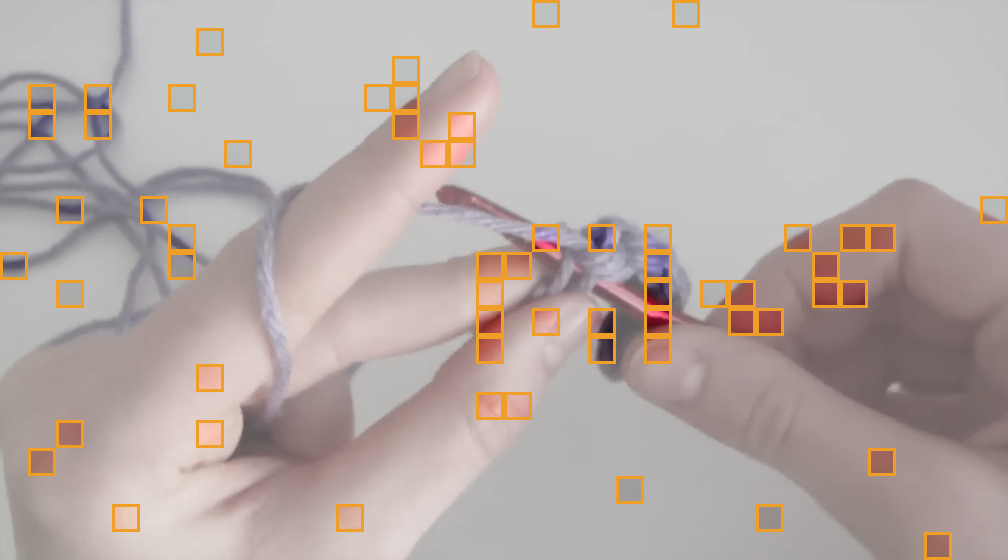}\par
        \vspace{1pt}
        {\footnotesize
          \textbf{(a1) AdaInfoSelector (803/11520 tokens, 6.97\%)}\par
        }

        \vspace{4pt}

        \includegraphics[width=0.32\linewidth]{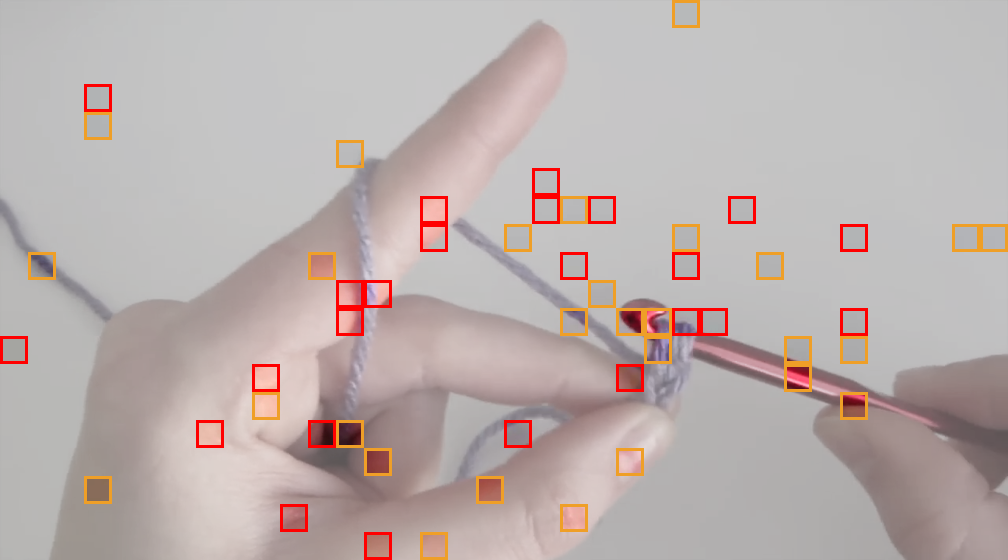}\hfill
        \includegraphics[width=0.32\linewidth]{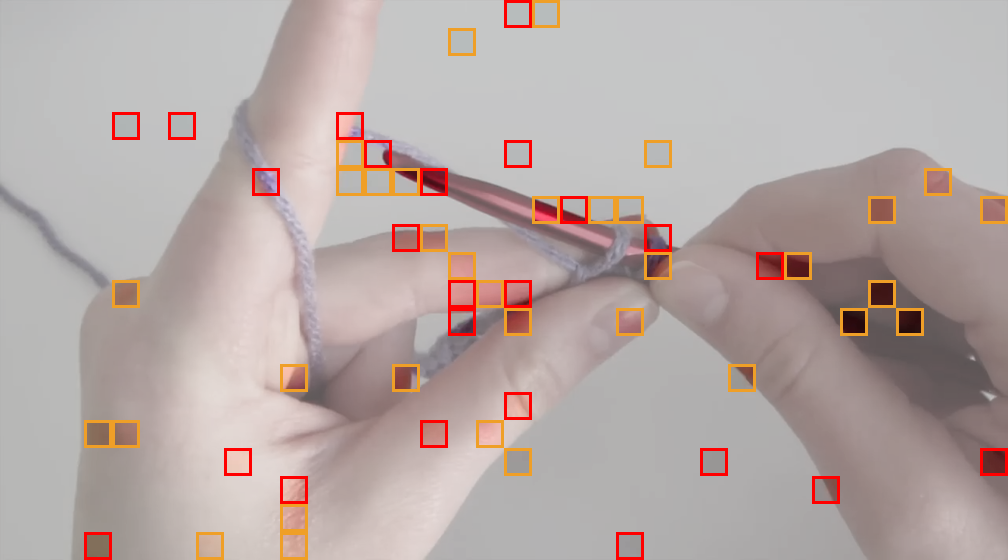}\hfill
        \includegraphics[width=0.32\linewidth]{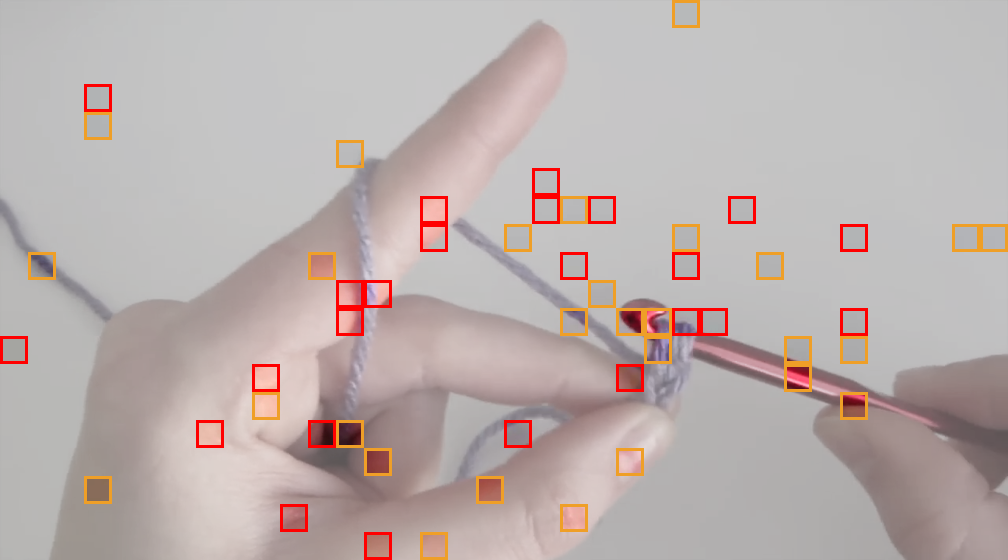}\par
      \end{minipage}
      &
      \begin{minipage}[t]{0.43\linewidth}
        \vspace{0pt}%
        \centering

        \RetentionPanel{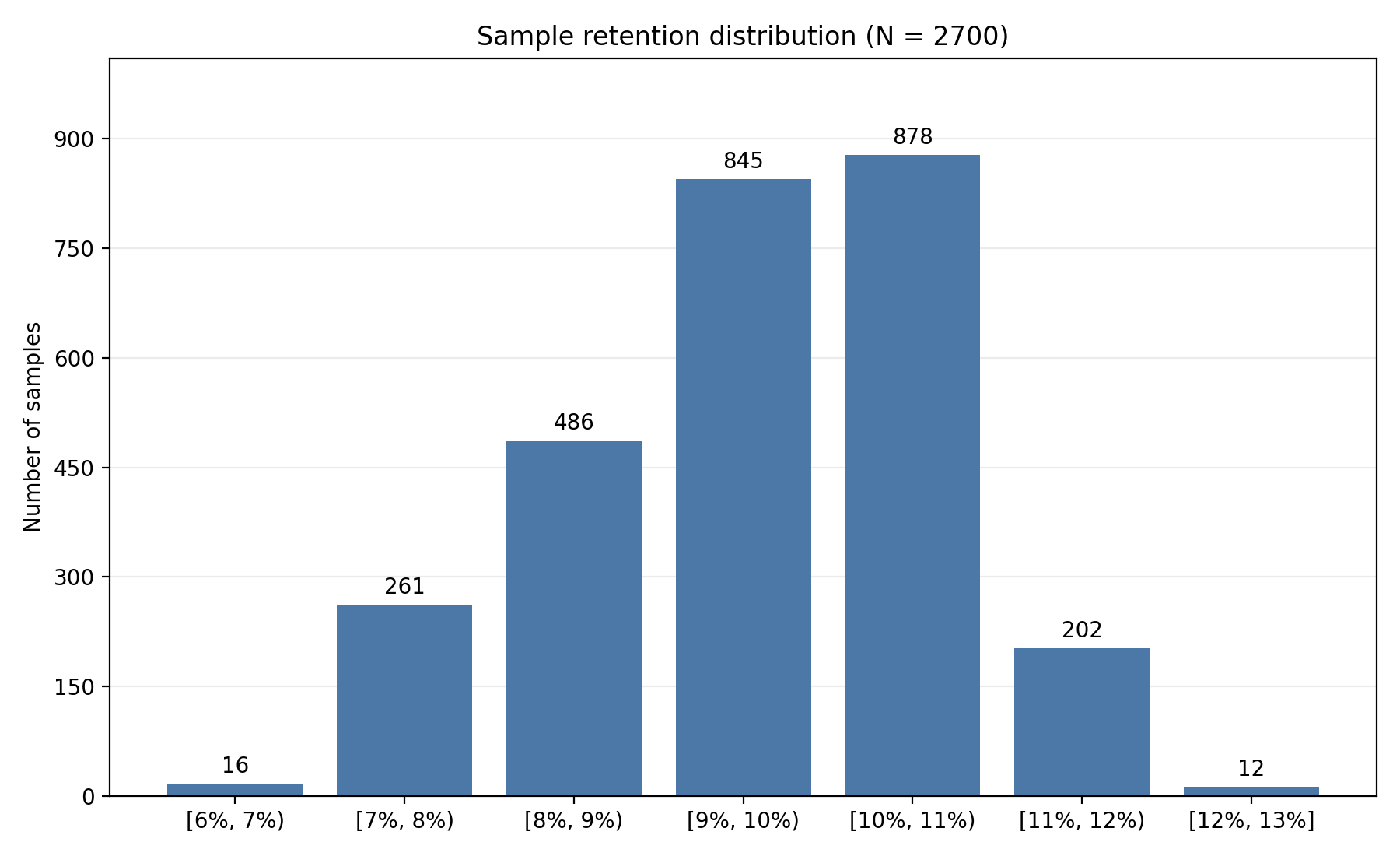}{VideoMME}%
        \hspace{0.04\linewidth}%
        \RetentionPanel{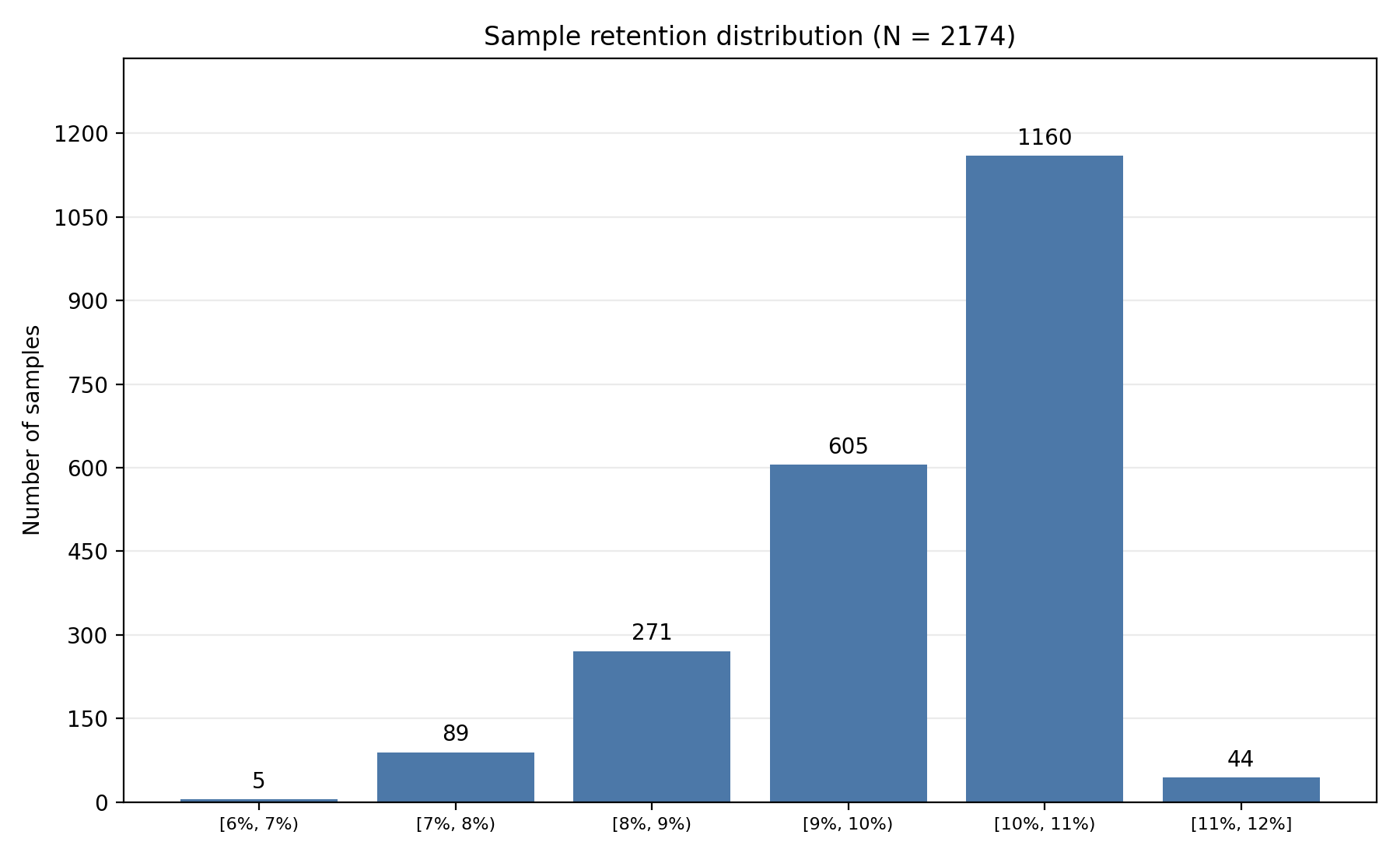}{MLVU}\par

        \vspace{2pt}

        \RetentionPanel{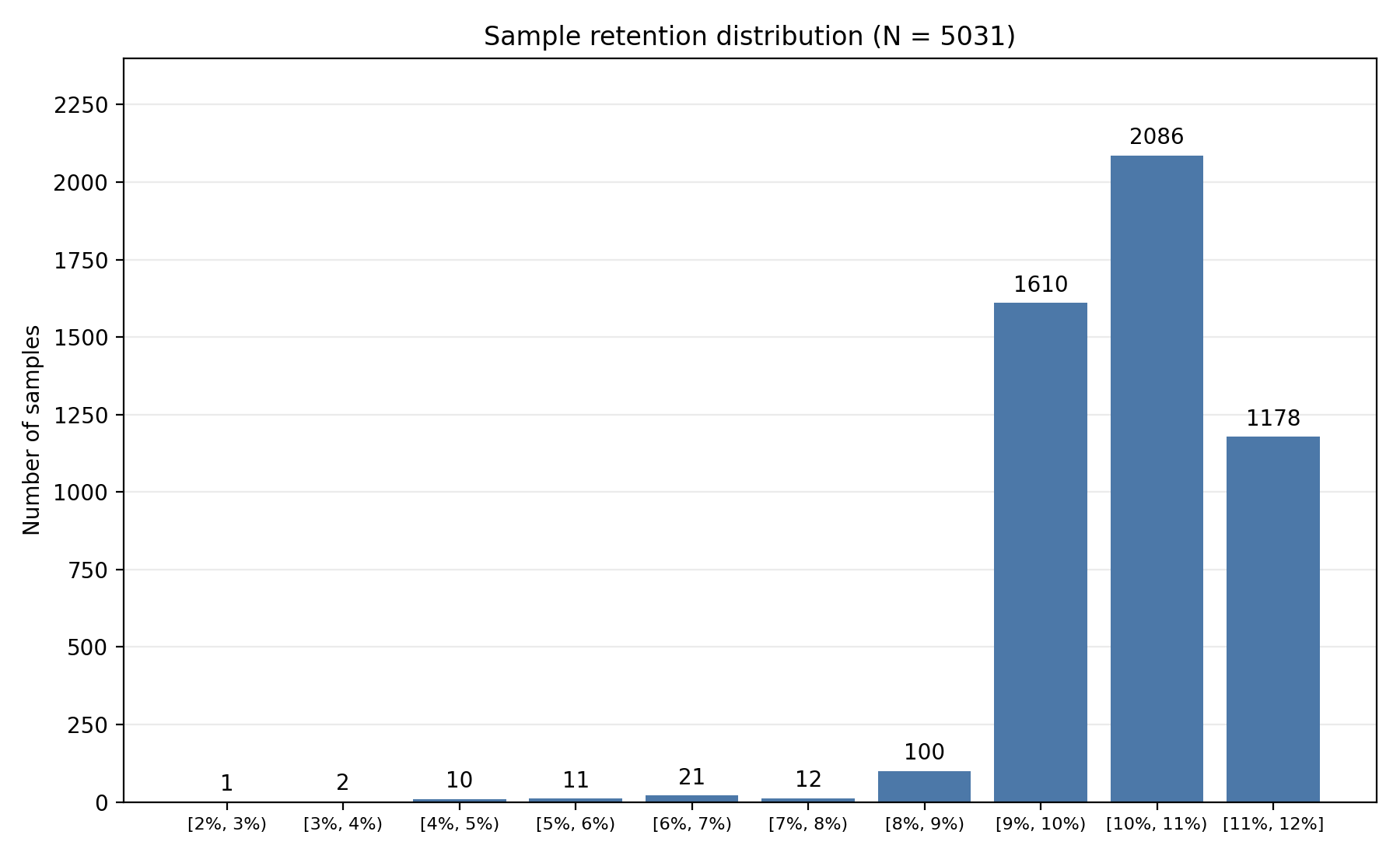}{EgoSchema}%
        \hspace{0.04\linewidth}%
        \RetentionPanel{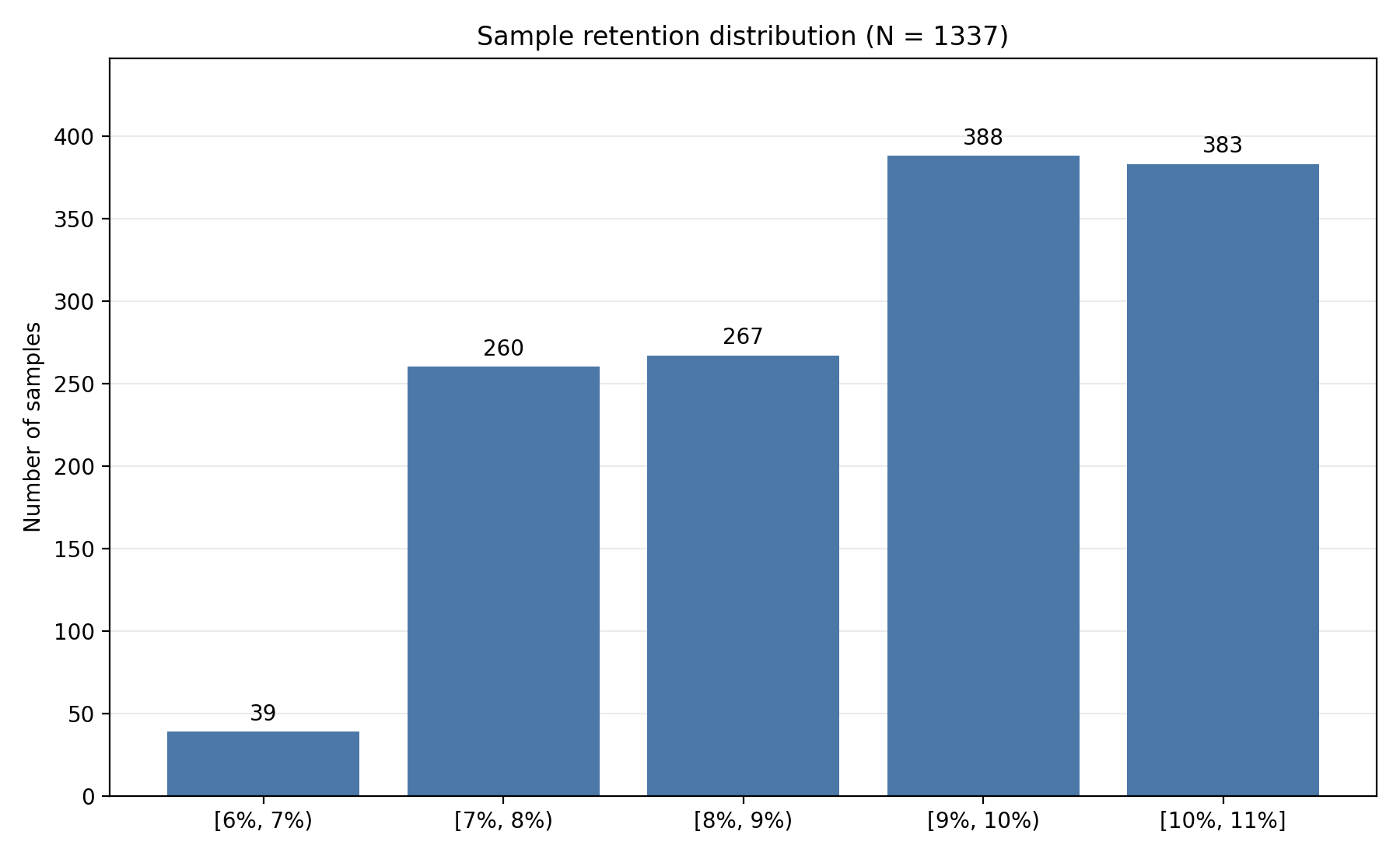}
                       {LongVideoBench}\par
      \end{minipage}
      \\[1pt]
      {\footnotesize\strut\textbf{(a2) Fixed budget (1152/11520 tokens, 10\%)}}
      &
      {\footnotesize
        \raisebox{-4pt}{\strut\textbf{(b) Token retention distributions}}}
    \end{tabular}\par
  }

  \captionsetup{hypcap=false}
  \captionof{figure}{%
    \textbf{(a)} Qualitative comparison between our adaptive and fixed-budget token selection on the same video. The red blocks indicate redundant tokens selected under a fixed budget, which causes redundancy in videos with repetitive scenes and simple motion.
    \textbf{(b)} Sample-level token retention distributions of AdaInfoSelector on four benchmarks. The varied retention ratios reflect the intrinsic information variations across videos, demonstrating that AdaInfoSelector can adaptively determine global token budgets based on information content.
  }
  \label{fig:qualitative_combined}%
  \captionsetup{hypcap=true}
\end{strip}%

%% file: sec/0_abstract.tex
\begin{abstract}
While Video Large Language Models (Video LLMs) have demonstrated remarkable capabilities in video understanding, they face significant computational bottlenecks due to overwhelming amount of video tokens. Existing token compression methods, whether applying uniform compression or distributing varying budgets across segments, remain constrained by a predetermined global budget. Consequently, they fail to adapt to the diverse video content, resulting in either redundancy or information loss. Motivated by rate-distortion theory, we propose \textbf{AdaInfoSelector}, a novel training-free, adaptive token compression framework. Specifically, to adaptively capture key visual information, we design a top-down Information-Density-based Dynamic Routing Tree (DRT) to partition video tokens into subsets of descending priority. We further develop an Information-Theory-Guided Adaptive Selection strategy (IAS), which dynamically constructs a compact and representative token subset across the prioritized subsets within a prescribed information loss tolerance. Finally, the remaining unselected tokens are merged into the subset based on feature similarity, substantially eliminating spatiotemporal redundancy. 
Extensive experiments demonstrate that AdaInfoSelector achieves superior performance across representative Video LLMs and comprehensive video benchmarks, including VideoMME, MLVU, LongVideoBench, and EgoSchema. Notably, AdaInfoSelector retains \textbf{96.1\%} of the original performance on Qwen2.5-VL while compressing tokens by \textbf{92.2\%}. Furthermore, it preserves \textbf{95.2\%} relative accuracy on Qwen3-VL with \textbf{90.3\%} token reduction. 
\end{abstract}

%% file: sec/1_intro.tex
\section{Introduction}
\label{sec:intro}

With the rapid advancement of Multimodal Large Language Models (MLLMs)~\cite{team2023gemini,liu2024improved,liu2024llavanext,li2023blip,liu2023visual,huang2024empirical,cai2024internlm2} in multimodal tasks, Video LLMs~\cite{bai2025qwen25vltechnicalreport,bai2025qwen3vltechnicalreport,wang2024qwen2vlenhancingvisionlanguagemodels,lillava,zhangllava,jin2024chat} have also demonstrated exceptional capabilities in video understanding, enabling them to process complex video content and perform accurate reasoning. However, the number of visual tokens imposes massive computational and memory overhead. Therefore, to address the excessive overhead, existing studies~\cite{tao2025dycoke, FASTV, du2026unified,zhang2026onetoken,supriseICLR,metaATA} focus on reducing the number of visual tokens to alleviate the computational cost.

Despite recent advances in visual token reduction, most existing approaches adopt fixed compression budgets~\cite{fang2026vtc,zhang2026d2pruner,wang2026earlytom,shaoholitom,fanflashvid} within frames or segments, overlooking inter-frame information variations. To address this issue, some methods~\cite{li2026semvid, qi2026adapttoken, s3prune, zhou2026gtr} allocate budgets adaptively according to inter-segment distributional discrepancies. While these methods account for local information shifts, they perform inaptly by a predetermined global budget, failing to adapt to the diverse video content, thus resulting in either redundancy or information loss~\cite{ye2026infotok,atanov2026videoflextok}. Specifically, videos with high appearance redundancy retain unnecessary tokens, whereas complex videos with dynamic temporal information and scene transitions suffer from insufficient visual evidence (as illustrated in Fig.~\ref{fig:qualitative_combined} (a)).

In fact, to achieve a good balance between performance and efficiency in video understanding, the video token compression should be able to adaptively determine the global budget based on the video content. 
At its core, visual token compression for video understanding aims to achieve a favorable trade-off between performance and efficiency~\cite{fanflashvid,shenfastvid,du2026unified,shaoholitom}. From this perspective, the objective naturally aligns with rate-distortion theory~\cite{shannon1993coding}, which seeks to balance reconstruction distortion and compression rate. Inspired by this principle, we formulate adaptive visual token selection as identifying the minimal token subset within a tolerable relative information loss. 

Built on this perspective, we propose a training-free, adaptive token compression framework named \textbf{AdaInfoSelector}, integrating the Information-Density Dynamic Routing Tree (DRT) to capture key visual cues and Information-Theory-Guided Adaptive Selection (IAS) to adaptively select tokens by information content. Specifically, we utilize DRT, a parameter-free three-layer dynamic routing tree, which partitions video tokens into hierarchical subsets with descending priority based on semantic attributes, and adaptively determines the routing order by maximizing the information density of the highest-priority node. Then the IAS performs greedy selection driven by marginal information gain under hierarchical priority constraints and a prescribed information loss tolerance. Working together, the
informative visual tokens are adaptively selected, and the remaining tokens are merged into the selected set by feature similarity, producing the compact tokens fed into the LLM. Overall, through a fine-grained dynamic routing tree and information-guided adaptive token selection, AdaInfoSelector not only adaptively selects informative tokens according to video content, but also dynamically determines the global token budget, achieving a good balance between performance and efficiency.


To validate the effectiveness of our method, we conducted extensive experiments using two general video LLMs (i.e., Qwen2.5-VL~\cite{bai2025qwen25vltechnicalreport} and Qwen3-VL~\cite{bai2025qwen3vltechnicalreport}) and four representative video understanding benchmarks (VideoMME~\cite{videoMME}, MLVU~\cite{zhou2025mlvu}, LongVideoBench ~\cite{wu2024longvideobench}, and EgoSchema~\cite{mangalam2023egoschema}). These benchmarks cover videos of varying durations and diverse reasoning tasks. Experimental results indicate that AdaInfoSelector achieves outstanding performance across all benchmarks. Notably, while reducing visual tokens by \textbf{92.2}\%, AdaInfoSelector achieves a relative accuracy of \textbf{96.1}\% on Qwen2.5-VL-7B across all benchmarks, and maintains \textbf{95.2}\% relative accuracy on Qwen3-VL with a \textbf{90.3}\% token reduction. In comparison, AdaInfoSelector outperforms FlashVID by 0.3 points on Qwen2.5-VL-7B while retaining only \textbf{7.8}\% of the original tokens. Furthermore, ablation studies and in-depth analysis demonstrate the effectiveness of each component in AdaInfoSelector.

In summary, our main contributions are three-fold:

\textbf{(1)} We establish a rate-distortion perspective for visual token compression, formulating it as a constrained optimization problem that adaptively adjusts the overall token budgets according to video information content.

\textbf{(2)} We introduce AdaInfoSelector, a training-free adaptive compression framework, which employs Information-Density Dynamic Routing Tree (DRT) to partition video tokens into priority-aware hierarchical subsets and leverages Information-Theory-Guided Adaptive Selection (IAS) to greedily select informative tokens under a prescribed loss tolerance.

\textbf{(3)} Extensive experiments demonstrate that AdaInfoSelector exhibits superior performance across multiple Video LLMs and benchmarks, showcasing strong video understanding capabilities under constrained budgets.

\begin{figure*}[t]
  \centering
  \includegraphics[width=1.0\linewidth]{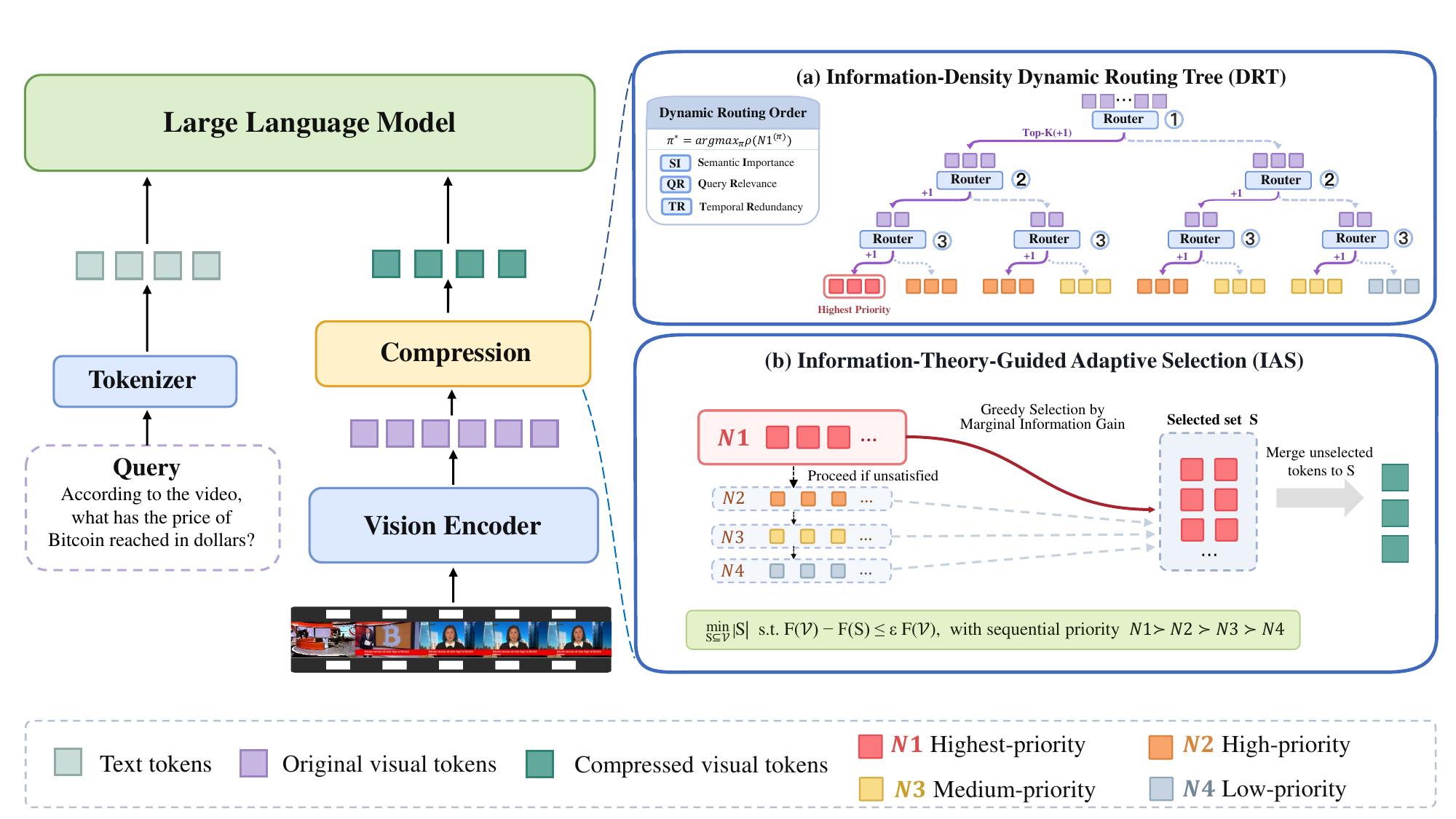}
  \caption{The overview of \textbf{AdaInfoSelector}. We first employ the Information-Density Dynamic Routing Tree to partition visual tokens into hierarchical subsets of descending priority based on their importance, effectively capturing key visual cues within the video. Subsequently, we leverage Information-Theory-Guided Adaptive Selection to greedily select informative tokens driven by marginal information gain under a prescribed loss tolerance, \textbf{proceeding to lower-priority subsets only after higher-priority ones are exhausted}. Finally, remaining tokens are merged into the selected set via feature similarity to eliminate redundancy before feeding into the LLM.}
  \label{fig:framework}
\end{figure*}

%% file: sec/2_related_work.tex
\section{Related Work}
\label{sec:Related Work}
\textbf{Video LLMs.}  
With the rapid development of MLLMs~\cite{team2023gemini,liu2024improved,liu2024llavanext,li2023blip,liu2023visual,huang2024empirical}, Video LLMs~\cite{bai2025qwen25vltechnicalreport,bai2025qwen3vltechnicalreport,wang2024qwen2vlenhancingvisionlanguagemodels,lillava,zhangllava,jin2024chat,maaz2024video,song2024moviechat,shenlongvu,zohar2025apollo} have also emerged. Among them, Qwen2.5-VL~\cite{bai2025qwen25vltechnicalreport} further introduces dynamic FPS sampling and an absolute time encoding mechanism, while Qwen3-VL~\cite{bai2025qwen3vltechnicalreport} incorporates DeepStack integration to fuse multi-level features from ViT. Chat-UniVi~\cite{jin2024chat} utilizes a parameter-free DPC-KNN~\cite{dpcknn} clustering algorithm to uniformly process images and videos into multi-scale dynamic visual tokens, and MovieChat~\cite{song2024moviechat} constructs a memory mechanism comprising dense short-term memory and sparse long-term memory. Video-ChatGPT~\cite{maaz2024video} performs average pooling in both the spatial and temporal dimensions. In addition, LLaVA-OneVision~\cite{lillava} adopts the design of AnyRes, demonstrating strong video understanding capabilities through task transfer from images. LLaVA-Video~\cite{zhangllava}, meanwhile, introduces the SlowFast~\cite{feichtenhofer2019slowfast} video representation mechanism to balance the number of video frames and visual tokens.
Our method is evaluated on multiple representative VideoLLMs (i.e., Qwen2.5-VL and Qwen3-VL) across four video benchmarks for comprehensive evaluation.

\noindent\textbf{Visual Token Reduction.} Although Video LLMs have demonstrated strong capabilities in video understanding, processing excessive visual tokens incurs significant computational overhead, which grows with the number of input frames. To improve inference efficiency, recent studies~\cite{shenlongvu,cheng2024videollama2, FASTV} focus on reducing visual tokens. Existing training-free video compression methods~\cite{FASTV,zhang2025flexselect,zhangCDPruner,huang2025prunevid,shaoholitom,fu2024framefusion,li2026AOT,yang2025visionzip,hyun2025STTM} can be broadly categorized into \textit{token pruning} and \textit{token merging}. Token pruning methods~\cite{li2026semvid,zhangCDPruner, FASTV,yang2025visionzip, li2026AOT} select key visual tokens based on content observation signals, such as query relevance and semantic importance. For instance, CDPruner~\cite{zhangCDPruner} and FastV~\cite{FASTV} select query-relevant tokens before and within the LLM, while VisionZip~\cite{yang2025visionzip} and AOT~\cite{li2026AOT} identify semantically important tokens based on attention scores. Token merging methods~\cite{du2026unified, kang2026ottvid,huang2025prunevid,shaoholitom,fanflashvid,shenfastvid} compress tokens across spatiotemporal dimensions. PruneVID~\cite{huang2025prunevid} and HoliTom~\cite{shaoholitom} divide video tokens into static and dynamic attributes and employ clustering-based compression~\cite{dpcknn} using feature similarity. FlashVID~\cite{fanflashvid} constructs a spatiotemporal redundancy tree to compress tokens across different inter-frame regions, while FastVID~\cite{shenfastvid} utilizes segment anchors to achieve spatiotemporal compression. Despite their effectiveness, these methods overlook the intrinsic information complexity of videos. In contrast, we propose Information-Density Dynamic Routing Tree and Information-Theory-Guided Adaptive Selection, capturing video information density and adaptively preserving key visual tokens via marginal information gain.

\noindent\textbf{Adaptive Token Compression.} 
To address inter-frame information disparities in videos, some methods~\cite{li2026semvid, qi2026adapttoken, s3prune, zhou2026gtr} implement adaptive budget allocation based on distributional discrepancies across segments.  SemVID~\cite{li2026semvid} assigns frame-wise budgets according to query relevance and inter-frame variations, while AdaptToken~\cite{qi2026adapttoken} leverages the model's response entropy for segment-level token budget allocation. Despite capturing local variations, these methods rely on fixed global budgets, leading to either redundancy or information loss. Recent studies in video tokenizers~\cite{ye2026infotok, atanov2026videoflextok,yan2025elastictok} indicate that fixed-length compression overlooks the inherent complexity of videos, whereas the optimal compression length should scale with the video content. For instance, InfoTok~\cite{ye2026infotok} designs an ELBO-based router to decide the compression rate for adaptive video tokenization. However, such methods not only require substantial training overhead, but also focus on seeking minimal token representations for high-fidelity video reconstruction. In contrast, under low-retention lossy compression, AdaInfoSelector achieves a better performance-efficiency trade-off for video understanding in a training-free manner.

%% file: sec/3_method.tex
\section{Method}
\label{sec:Method}

Motivated by rate-distortion theory~\cite{shannon1993coding}, we propose AdaInfoSelector, a training-free, Information-Theory-Guided adaptive token compression framework. As illustrated in Fig.~\ref{fig:framework}, AdaInfoSelector comprises two modules: the Information-Density Dynamic Routing Tree and Information-Theory-Guided Adaptive Selection. Specifically, DRT first partitions video tokens into subsets of descending priority (Sec.~\ref{DRT}), after which IAS processes these subsets in descending order and adaptively selects tokens by marginal information gain until the relative information loss falls within a prescribed tolerance (Sec.~\ref{IAS}). Overall, AdaInfoSelector adaptively selects important visual tokens based on information content and dynamically determines the global token budget.

\subsection{Preliminary}
\paragraph{Problem Formulation.} Visual token compression seeks to balance performance and efficiency~\cite{fanflashvid,shenfastvid,du2026unified,shaoholitom}, which naturally aligns with rate-distortion theory~\cite{shannon1993coding}. Specifically, the rate-distortion function $R(D)$ characterizes the minimum rate required to represent a source within a given distortion tolerance $D$:
\begin{equation}
  R(D) = \inf_{p(z|x)} I(X; Z) \quad \text{s.t.} \quad \mathbb{E}[d(X, Z)] \le D,
  \label{eq:rate-distortion}
\end{equation}
where $X$ denotes the input signal, $Z$ represents its compressed representation, and $I(X; Z)$ is the mutual information quantifying the information retained between $X$ and $Z$, while $d(X, Z)$ is a metric measuring distortion.

Inspired by the rate-distortion function, we formulate visual token compression as seeking the minimal visual token subset within a prescribed relative information-loss tolerance:
\begin{equation}
  \min_{S \subseteq \mathcal{V}} \; |S| \quad \text{s.t.} \quad F(\mathcal{V}) - F(S) \le \epsilon F(\mathcal{V}),
  \label{eq:token_selection_obj}
\end{equation}
where $\mathcal{V}$ denotes the full set of original visual tokens, and $S \subseteq \mathcal{V}$ represents the selected token subset with cardinality $|S|$. Here, $F(\cdot)$ is a set function quantifying information content, such that $F(\mathcal{V})$ and $F(S)$ serve as information proxies for the original token set and the retained subset, respectively. The hyperparameter $\epsilon \in (0, 1)$ controls the relative information-loss tolerance.

\noindent\textbf{Information Proxy.}
To effectively estimate the intrinsic information content of a token set, inspired by the lossy coding rate~\cite{ma2007segmentation}, we define a $\log\det$ set function $F: 2^{\mathcal{V}} \to \mathbb{R}_{\ge 0}$ over the token feature space to quantify the information of any subset $S \subseteq \mathcal{V}$:
\begin{equation}
  F(S) = \frac{1}{2} \log \det \left( \mathbf{I}_{|S|} + \mathbf{K}_{SS} \right),
  \label{eq:logdet_proxy}
\end{equation}
where $\mathbf{K}_{SS} = \mathbf{V}_S \mathbf{V}_S^\top \in \mathbb{R}^{|S| \times |S|}$ denotes the pairwise cosine similarity kernel matrix, $\mathbf{V}_S \in \mathbb{R}^{|S| \times d }$ is the $\ell_2$-normalized feature matrix of subset $S$ (with $\|\mathbf{v}_i\|_2 = 1$), $\mathbf{I}_{|S|}$ is the $|S| \times |S|$ identity matrix. Geometrically, this function measures the regularized log-ellipsoid volume spanned by the feature vectors in $S$ under a fixed noise scale ($\sigma^2 = 1$), and satisfies monotone submodularity.

Building upon $F(S)$, we define the \emph{information density} $\rho(S)$ of the subset $S$ as the information content per token:
\begin{equation}
  \rho(S) = \frac{F(S)}{|S| + \varepsilon_0},
  \label{eq:info_density}
\end{equation}
where $\varepsilon_0 > 0$ is a small smoothing constant to prevent division by zero. A higher $\rho(S)$ indicates a richer visual feature distribution and less visual redundancy within $S$.
\subsection{Information-Density Dynamic Routing Tree}
\label{DRT}
Visual information within videos is inherently non-uniform, with information density varying significantly across regions. To capture key visual tokens and provide semantic priors for subsequent adaptive selection, we propose the \mbox{Information-Density} Dynamic Routing Tree (DRT), which partitions video tokens into priority-ordered subsets.

Given a set of $N$ visual tokens $\mathcal{V} = \{1, \dots, N\}$ with feature matrix $\mathbf{V} \in \mathbb{R}^{N \times d}$, DRT is structured as a three-layer binary tree incorporating three semantic attributes: Semantic Importance (SI), Query Relevance (QR), and Temporal Redundancy (TR). At each layer, a local Top-$K$ selection is performed on the current node subset $\mathcal{V}_u \subseteq \mathcal{V}$ based on the corresponding semantic attribute, splitting $\mathcal{V}_u$ into a selected subset and its complement.

The semantic importance router is designed to filter out a candidate set with key semantic information. Specifically, since Qwen2.5-VL~\cite{bai2025qwen25vltechnicalreport} and Qwen3-VL~\cite{bai2025qwen3vltechnicalreport} lack an explicit [CLS] token, we first obtain the attention matrix from the final layer of the visual encoder, and then approximate the [CLS] attention $\tilde{a}_{\text{CLS}}$ via averaging over query tokens within each frame~\cite{fanflashvid,li2026AOT}. Based on $\tilde{a}_{\text{CLS}}$, we perform a Top-$K$ selection to identify tokens with high semantic importance:
\begin{equation}
  \mathcal{V}_{u,\mathrm{SI}} = \operatorname{Top-K}\!\left(\{\tilde{a}_{\mathrm{CLS}, i}\}_{i \in \mathcal{V}_u}\right).
  \label{eq:router-si}
\end{equation}

The query-relevance router is guided by the textual query $\bar{\mathbf{q}}$. By computing the cosine similarity between the text query $\bar{\mathbf{q}}$ and the visual token $\mathbf{v}_i$, a Top-$K$ selection is performed to retrieve highly query-relevant visual tokens:
\begin{equation}
  \begin{gathered}
    r_i = \frac{\mathbf{v}_i^\top \bar{\mathbf{q}}}{\Vert{}\mathbf{v}_i\Vert{}_2 \Vert{}\bar{\mathbf{q}}\Vert{}_2}, \\
    \mathcal{V}_{u,\mathrm{QR}} = \operatorname{Top-K}\!\left(\{r_i\}_{i \in \mathcal{V}_u}\right),
  \end{gathered}
  \label{eq:router-qr}
\end{equation}
where $\bar{\mathbf{q}}$ denotes the average-pooled representation vector of the text query features, and $r_i$ represents the degree of relevance between $\bar{\mathbf{q}}$ and $\mathbf{v}_i$.

The temporal redundancy router is designed to select temporally dynamic token candidates. We compute the average feature similarity at the same spatial locations across different frames to serve as the metric \cite{huang2025prunevid} for temporal redundancy. Based on this metric, a Top-$K$ selection is performed to identify tokens exhibiting high temporal dynamics:
\begin{equation}
  \begin{gathered}
    \bar{s}_{\mathrm{temporal}}^j = \frac{2}{T'(T'-1)} \sum_{t < t'} \operatorname{sim}(\mathbf{V}_{t,j}, \mathbf{V}_{t',j}), \\
    \mathcal{V}_{u,\mathrm{TR}} = \operatorname{Top-K}\!\left(\{1 - \bar{s}_{\mathrm{temporal}}^i\}_{i \in \mathcal{V}_u}\right),
  \end{gathered}
  \label{eq:router-tr}
\end{equation}
where $\bar{s}_{\text{temporal}}^j$ denotes the average temporal redundancy at spatial location $j$, with higher values indicating greater redundancy in that region. $\operatorname{sim}(\mathbf{V}_{t,j}, \mathbf{V}_{t',j})$ represents the cosine similarity between tokens at the same spatial location $j$ across any two arbitrary frames $t$ and $t'$ (where $t < t'$).

For any given routing order $\pi\in \operatorname{Perm}(\{\mathrm{SI}, \mathrm{QR}, \mathrm{TR}\})$, $\mathcal{V}$ is partitioned into eight leaf nodes after three routing layers. For each token $i \in \mathcal{V}$, let $c(i) \in \{0, 1, 2, 3\}$ denote the number of semantic attributes satisfied during routing. Based on $c(i)$, we group the tokens into four subsets with decreasing priority $\mathcal{N}_1^{(\pi)} \succ \mathcal{N}_2^{(\pi)} \succ \mathcal{N}_3^{(\pi)} \succ \mathcal{N}_4^{(\pi)}$ :
\begin{equation}
  \mathcal{N}_k^{(\pi)} = \big\{ i \in \mathcal{V} \;\big\vert\; c(i) = 4 - k \big\}.
  \label{eq:priority-subsets}
\end{equation}

Since different routing orders $\pi$ yield different nested subset partitions, we adaptively search for the optimal routing order to maximize the information density of $\mathcal{N}_1^{(\pi)}$:
\begin{equation}
  \pi^* = \arg\max_{\pi \in \operatorname{Perm}(\{\mathrm{SI}, \mathrm{QR}, \mathrm{TR}\})} \rho\!\left(\mathcal{N}_1^{(\pi)}\right).
  \label{eq:optimal-pi}
\end{equation}

Benefiting from the globally optimal selection of $\pi^*$, $\mathcal{N}_1^{(\pi^*)}$ achieves the maximum information density among all possible routing permutations, retaining rich semantic information while minimizing internal visual redundancy. Ultimately, DRT produces the priority-ordered subsets $\{\mathcal{N}_k^{(\pi^*)}\}_{k=1}^4$, providing semantic and information-density priors for the subsequent IAS module.

\subsection{Adaptive Selection Strategy}
\label{IAS}
Having obtained semantic and information-density priors, we introduce Information-Theory-Guided Adaptive Selection to adaptively determine the global budget from the video's information content and select more informative tokens.

Given a relative information loss tolerance $\epsilon \in (0, 1)$, IAS aims to find a minimum token subset $S \subseteq \mathcal{V}$ while adhering to the priority constraints:
\begin{equation}
\begin{aligned}
\min_{S \subseteq \mathcal{V}} \ |S| \quad \text{s.t.} \quad & F(S) \ge (1 - \epsilon) F(\mathcal{V}), \\
& \mathcal{N}_1 \succ \mathcal{N}_2 \succ \mathcal{N}_3 \succ \mathcal{N}_4.
\end{aligned}
\end{equation}
Substituting $F(S)=\frac{1}{2} \log \det \left( \mathbf{I}_{|S|} + \mathbf{K}_{SS} \right)$ casts the original problem into a monotone submodular minimum set cover problem with partial-order constraints. We adopt a greedy strategy to approximate the solution. Specifically, we select tokens with the largest marginal information gain from the highest-priority subset $\mathcal{N}_1$, followed sequentially by $\mathcal{N}_2, \mathcal{N}_3$ and $\mathcal{N}_4$, stopping once the selected tokens satisfy the information loss constraint.

Let $S^{(t)}$ denote the selected subset at step $t$ (initialized with $S^{(0)} = \varnothing$). By the matrix determinant lemma, the marginal gain for $i \notin S^{(t)}$ is expressed as:
\begin{equation}
  \Delta(i \mid S^{(t)}) = F(S^{(t)} \cup \{i\}) - F(S^{(t)}) = \frac{1}{2}\log(1 + \delta_i^{(t)}),
  \label{eq:marginal_gain}
\end{equation}
where $\delta_i^{(t)} = \mathbf{v}_i^\top \left( \mathbf{I}_d +  \sum_{j \in S^{(t)}} \mathbf{v}_j \mathbf{v}_j^\top \right)^{-1} \mathbf{v}_i $ denotes the conditional novelty of candidate token $i$ relative to the selected set, penalizing feature components along directions already well-spanned by $S^{(t)}$.

Since $\Delta(i \mid S^{(t)})$ is monotonically increasing with respect to $\delta_i^{(t)}$, the greedy selection criterion at step $t+1$ simplifies directly to:
\begin{equation}
  i_{t+1} = \arg\max_{i \in \mathcal{N}_{k^*} \setminus S^{(t)}} \delta_i^{(t)},
  \label{eq:greedy_step}
\end{equation}
where $k^* = \min\{k \mid \mathcal{N}_k \setminus S^{(t)} \neq \varnothing\}$ indexes the highest-priority subset with remaining unselected candidates.

Upon selecting $i_{t+1}$, we recursively compute $\delta_i^{(t+1)}$ for all remaining candidates using the Sherman-Morrison formula~\cite{sherman1950adjustment} to avoid repeated matrix inversions. The greedy iteration outputs the final subset $S^{(t+1)}$ once the cumulative information satisfies the stopping criterion:
\begin{equation}
  F(S^{(t+1)}) = \sum_{\tau=0}^{t} \Delta(i_{\tau+1} \mid S^{(\tau)}) \ge (1 - \epsilon)F(\mathcal{V}).
  \label{eq:stopping_criterion}
\end{equation}
Finally, the remaining tokens are merged into the selected set based on feature similarity, preserving residual information and eliminating spatiotemporal redundancy:
\begin{equation}
(\mathbf{v}_j^t)^* = \beta \cdot \mathbf{v}_j^t + (1 - \beta) \cdot \frac{\sum_{i \to j} \text{sim}(i, j) \cdot \mathbf{v}_i^s}{\sum_{i \to j}\text{sim}(i, j)},
\end{equation}
where $\beta$ is the fusion coefficient. $(\mathbf{v}_j^t)^*$ updates the selected token $\mathbf{v}_j^t$, and the fusion matches each remaining token $\mathbf{v}_i^s$ to its nearest selected neighbor $\mathbf{v}_j^t$.

%% file: sec/4_experiment.tex
\begin{table*}[t]
  \centering
  \caption{\textbf{Performance comparison of different methods on Qwen2.5-VL-7B}. \textbf{Avg} denotes the average performance across the four benchmarks, \textbf{Score} represents the absolute average score, and \textbf{Rel. Acc} indicates the relative performance percentage compared to the Vanilla baseline. The best results are highlighted in \textbf{bold}, and the second-best are \underline{underlined}. Retention rates are averaged across all samples per benchmark due to our adaptive selection.}
  \label{tab:qwen25vl_main}
  \small
  \setlength{\tabcolsep}{5pt}
  \begin{tabular}{@{}l c cccc ccc cc@{}}
    \toprule
    \multirow{2}{*}{\textbf{Method}} &
    \textbf{Retention} &
    \multicolumn{4}{c}{\textbf{VideoMME}} &
    \textbf{EgoSchema} & \textbf{LongVideo} & \textbf{MLVU} &
    \multicolumn{2}{c}{\textbf{Avg}} \\
    \cmidrule(lr){3-6}\cmidrule(lr){7-7}
    \cmidrule(lr){9-9}\cmidrule(lr){10-11}
    & \textbf{Ratio \(R\)} & Short & Medium & Long & Overall &
    Total & \textbf{Bench} & dev & Score & Rel.\ Acc (\%) \\
    \midrule
    \rowcolor[gray]{0.90}
    Vanilla & 100\% & 72.6 & 61.4 & 49.9 & 61.3 &
    58.3 & 58.9 & 59.2 & 59.4 & 100.0 \\
    \midrule
    FlashVID{\scriptsize(ICLR26)} & 40\% &
    \underline{72.4} & \textbf{60.4} & \textbf{50.8} & \textbf{61.2} &
    \underline{57.2} & \textbf{59.6} & \underline{58.8} &
    \underline{59.2} & \underline{99.7} \\
    \rowcolor{green!10}
    \textbf{Ours} & \textbf{38.3\%} &
    \textbf{72.8} & \underline{59.9} & \underline{50.6} & \underline{61.1} &
    \textbf{57.4} & \underline{59.1} & \textbf{59.6} &
    \textbf{59.3} & \textbf{99.8} \\
    \midrule
    FastV{\scriptsize(ECCV24)} & 20\% &
    69.4 & 57.0 & \textbf{51.2} & 59.2 & \textbf{57.1} & 54.2 & - & - & - \\
    VisionZip{\scriptsize(CVPR25)} & 20\% &
    69.6 & 57.2 & 50.2 & 59.0 & 56.6 & 56.3 & \textbf{60.3} & 58.1 & 97.8 \\
    FastVID{\scriptsize(NeurIPS25)} & 20\% &
    69.9 & 56.3 & 49.7 & 58.6 & 56.4 & 57.8 & 57.5 & 57.6 & 97.0 \\
    FlashVID{\scriptsize(ICLR26)} & 20\% &
    \underline{70.4} & \textbf{58.6} & 49.7 & \underline{59.6} &
    \underline{56.8} & \underline{58.1} & \underline{59.6} &
    \underline{58.5} & \underline{98.5} \\
    \rowcolor{green!10}
    \textbf{Ours} & \textbf{18.0\%} &
    \textbf{71.4} & \underline{57.9} & \underline{50.8} & \textbf{60.0} &
    \textbf{57.1} & \textbf{58.6} & 59.3 & \textbf{58.8} & \textbf{99.0} \\
    \midrule
    FastV{\scriptsize(ECCV24)} & 15\% &
    67.4 & 55.2 & \textbf{51.1} & 57.9 & \underline{56.5} & 52.2 & - & - & - \\
    VisionZip{\scriptsize(CVPR25)} & 15\% &
    68.8 & 56.7 & 49.1 & 58.2 & 55.7 & 56.3 & \textbf{59.6} & 57.5 & 96.8 \\
    FastVID{\scriptsize(NeurIPS25)} & 15\% &
    68.2 & \underline{56.9} & 49.4 & 58.2 & 56.0 &
    \underline{56.8} & 56.5 & 56.9 & 95.8 \\
    FlashVID{\scriptsize(ICLR26)} & 15\% &
    \underline{69.8} & \textbf{57.1} & 49.3 & \underline{58.7} &
    56.4 & \underline{56.8} & 58.9 & \underline{57.7} & \underline{97.1} \\
    \rowcolor{green!10}
    \textbf{Ours} & \textbf{13.3\%} &
    \textbf{70.8} & 56.6 & \underline{50.7} & \textbf{59.3} &
    \textbf{56.8} & \textbf{57.8} & \underline{59.3} &
    \textbf{58.3} & \textbf{98.1} \\
    \midrule
    FastV{\scriptsize(ECCV24)} & 10\% &
    63.7 & \underline{54.7} & \textbf{49.3} & 55.9 & 54.9 & 51.1 & - & - & - \\
    VisionZip{\scriptsize(CVPR25)} & 10\% &
    67.0 & \underline{54.7} & 47.6 & 56.4 & 55.5 & 54.5 & \textbf{58.7} & 56.3 & 94.8 \\
    FastVID{\scriptsize(NeurIPS25)} & 10\% &
    66.3 & 53.6 & \underline{49.0} & 56.3 & \underline{55.6} &
    55.4 & 56.1 & 55.9 & 94.1 \\
    FlashVID{\scriptsize(ICLR26)} & 10\% &
    \textbf{68.1} & \underline{54.7} & \underline{49.0} & \textbf{57.3} &
    \textbf{55.9} & \underline{57.1} & 56.9 & \underline{56.8} & \underline{95.6} \\
    \rowcolor{green!10}
    \textbf{Ours} & \textbf{7.8\%} &
    \underline{67.3} & \textbf{55.0} & \underline{49.0} & \underline{57.1} &
    55.5 & \textbf{57.8} & \underline{57.9} & \textbf{57.1} & \textbf{96.1} \\
    \bottomrule
  \end{tabular}
\end{table*}

\begin{table*}[t]
  \centering
  \caption{\textbf{Performance comparison of different methods on Qwen3-VL-8B}. The best results are highlighted in \textbf{bold}, and the second-best are \underline{underlined}. Retention rates are averaged across all samples per benchmark due to our adaptive selection.}
  \label{tab:qwen3vl_main}
  \small
  \setlength{\tabcolsep}{5pt}
  \resizebox{\textwidth}{!}{%
    \begin{tabular}{@{}l c cccc ccc cc@{}}
      \toprule
      \multirow{2}{*}{\textbf{Method}} &
      \textbf{Retention} &
      \multicolumn{4}{c}{\textbf{VideoMME}} &
      \textbf{EgoSchema} & \textbf{LongVideo} & \textbf{MLVU} &
      \multicolumn{2}{c}{\textbf{Avg}} \\
      \cmidrule(lr){3-6}\cmidrule(lr){7-7}
      \cmidrule(lr){9-9}\cmidrule(lr){10-11}
      & \textbf{Ratio \(R\)} & Short & Medium & Long & Overall &
      Total & \textbf{Bench} & dev & Score & Rel.\ Acc (\%) \\
      \midrule
      \rowcolor[gray]{0.90}
      Vanilla & 100\% &
      75.8 & 60.0 & 56.6 & 64.1 & 68.6 & 60.1 & 63.6 & 64.1 & 100.0 \\
      \midrule
      FastVID{\scriptsize(NeurIPS25)} & 20\% &
      \underline{73.4} & 58.9 & \underline{54.6} & 62.3 &
      64.7 & 58.7 & 60.2 & 61.5 & 95.9 \\
      FlashVID{\scriptsize(ICLR26)} & 20\% &
      \textbf{74.6} & \underline{59.2} & 54.0 & \underline{62.6} &
      \underline{66.7} & \textbf{59.1} & \underline{61.3} &
      \underline{62.4} & \underline{97.3} \\
      \rowcolor{green!10}
      \textbf{Ours} & \textbf{19.5\%} &
      73.3 & \textbf{59.7} & \textbf{55.1} & \textbf{62.7} &
      \textbf{66.8} & \underline{58.9} & \textbf{61.5} &
      \textbf{62.5} & \textbf{97.5} \\
      \midrule
      FastVID{\scriptsize(NeurIPS25)} & 15\% &
      71.9 & 56.2 & 53.2 & \underline{60.4} &
      64.2 & 58.0 & 59.7 & \underline{60.6} & \underline{94.5} \\
      FlashVID{\scriptsize(ICLR26)} & 15\% &
      \textbf{73.0} & \underline{58.6} & \underline{54.1} & \textbf{61.9} &
      \underline{65.9} & \textbf{58.5} & \underline{60.9} &
      \textbf{61.8} & \textbf{96.4} \\
      \rowcolor{green!10}
      \textbf{Ours} & \textbf{14.4\%} &
      \underline{72.3} & \textbf{59.0} & \textbf{54.2} & \textbf{61.9} &
      \textbf{66.1} & \underline{58.3} & \textbf{61.0} &
      \textbf{61.8} & \textbf{96.4} \\
      \midrule
      FastVID{\scriptsize(NeurIPS25)} & 10\% &
      68.8 & 54.4 & 52.4 & 58.6 &
      63.1 & \underline{57.4} & 58.9 & 59.5 & 92.8 \\
      FlashVID{\scriptsize(ICLR26)} & 10\% &
      \textbf{71.4} & \underline{56.8} & \textbf{53.4} & \underline{60.6} &
      \underline{64.6} & \underline{57.4} & \underline{60.2} &
      \underline{60.7} & \underline{94.7} \\
      \rowcolor{green!10}
      \textbf{Ours} & \textbf{9.7\%} &
      \underline{71.1} & \textbf{57.9} & \underline{53.1} & \textbf{60.7} &
      \textbf{65.1} & \textbf{57.6} & \textbf{60.5} &
      \textbf{61.0} & \textbf{95.2} \\
      \bottomrule
    \end{tabular}%
  }
\end{table*}

\begin{table*}[t]
  \centering
  \begin{minipage}[t]{0.49\textwidth}
    \centering
    \caption{\textbf{Fixed Top-$K$ budget comparison on Qwen2.5-VL-7B}.}
    \label{tab:topk_qwen25vl}
    \small
    \setlength{\tabcolsep}{3.2pt}
    \resizebox{\linewidth}{!}{%
      \begin{tabular}{@{}l c cccc cc@{}}
        \toprule
        \multirow{2}{*}{\textbf{Method}} & \textbf{Retention} & \textbf{Video} & \textbf{Ego} & \textbf{LongVideo} & \textbf{MLVU} & \multicolumn{2}{c}{\textbf{Avg}} \\
        \cmidrule(lr){7-8}
        & \textbf{Ratio \(R\)} & \textbf{MME} & \textbf{Schema} & \textbf{Bench} & & Score & Rel.\ (\%) \\
        \midrule
        \rowcolor[gray]{0.90}
        Vanilla & 100\% & 61.3 & 58.3 & 58.9 & 59.2 & 59.4 & 100.0 \\
        \midrule
        FlashVID & 20\% & 59.6 & 56.8 & \textbf{58.1} & \textbf{59.6} & 58.5 & 98.5 \\
        \rowcolor{green!10}
        \textbf{Ours} & 20\% & \textbf{60.3} & \textbf{57.2} & 57.8 & 59.4 & \textbf{58.7} & \textbf{98.8} \\
        \midrule
        FlashVID & 15\% & 58.7 & 56.4 & 56.8 & 58.9 & 57.7 & 97.1 \\
        \rowcolor{green!10}
        \textbf{Ours} & 15\% & \textbf{59.4} & \textbf{56.8} & \textbf{58.2} & \textbf{59.4} & \textbf{58.5} & \textbf{98.5} \\
        \midrule
        FlashVID & 10\% & 57.3 & 55.9 & 57.1 & 56.9 & 56.8 & 95.6 \\
        \rowcolor{green!10}
        \textbf{Ours} & 10\% & \textbf{58.1} & \textbf{56.0} & \textbf{57.7} & \textbf{58.0} & \textbf{57.5} & \textbf{96.8} \\
        \bottomrule
      \end{tabular}%
    }
  \end{minipage}\hfill
  \begin{minipage}[t]{0.49\textwidth}
    \centering
    \caption{\textbf{Fixed Top-$K$ budget comparison on Qwen3-VL-8B}.}
    \label{tab:topk_qwen3vl}
    \small
    \setlength{\tabcolsep}{3.2pt}
    \resizebox{\linewidth}{!}{%
      \begin{tabular}{@{}l c cccc cc@{}}
        \toprule
        \multirow{2}{*}{\textbf{Method}} & \textbf{Retention} & \textbf{Video} & \textbf{Ego} & \textbf{LongVideo} & \textbf{MLVU} & \multicolumn{2}{c}{\textbf{Avg}} \\
        \cmidrule(lr){7-8}
        & \textbf{Ratio \(R\)} & \textbf{MME} & \textbf{Schema} & \textbf{Bench} &  & Score & Rel.\ (\%) \\
        \midrule
        \rowcolor[gray]{0.90}
        Vanilla & 100\% & 64.1 & 68.6 & 60.1 & 63.6 & 64.1 & 100.0 \\
        \midrule
        FlashVID & 20\% & 62.6 & 66.7 & \textbf{59.1} & 61.3 & 62.4 & 97.3 \\
        \rowcolor{green!10}
        \textbf{Ours} & 20\% & \textbf{63.3} & \textbf{66.8} & 58.8 & \textbf{61.5} & \textbf{62.6} & \textbf{97.7} \\
        \midrule
        FlashVID & 15\% & 61.9 & 65.9 & 58.5 & \textbf{60.9} & 61.8 & 96.4 \\
        \rowcolor{green!10}
        \textbf{Ours} & 15\% & \textbf{62.4} & \textbf{66.1} & \textbf{58.6} & 60.7 & \textbf{62.0} & \textbf{96.7} \\
        \midrule
        FlashVID & 10\% & 60.6 & 64.6 & 57.4 & 60.2 & 60.7 & 94.7 \\
        \rowcolor{green!10}
        \textbf{Ours} & 10\% & \textbf{61.2} & \textbf{65.0} & \textbf{58.5} & \textbf{60.8} & \textbf{61.4} & \textbf{95.8} \\
        \bottomrule
      \end{tabular}%
    }
  \end{minipage}
\end{table*}

\section{Experiments}
\label{Experiments}

\subsection{Experimental Settings}
\label{main experimental settings}
\textbf{Benchmarks.} 
To validate the effectiveness and generalizability of AdaInfoSelector, we conduct experimental evaluations across four widely adopted video understanding benchmarks: VideoMME~\cite{videoMME}, MLVU~\cite{zhou2025mlvu}, LongVideoBench~\cite{wu2024longvideobench}, and EgoSchema~\cite{mangalam2023egoschema}. These benchmarks cover a broad spectrum of video understanding scenarios, including short, medium, and long videos.

\noindent\textbf{Compared baselines.} 
We compare our approach with four state-of-the-art training-free video compression baselines: (1) FastV \cite{FASTV}, which selects query-relevant tokens based on attention scores within the LLM. (2) VisionZip \cite{yang2025visionzip}, which extracts semantically important visual tokens utilizing attention maps from the vision encoder. (3) FastVID \cite{shenfastvid}, which leverages segment anchors to achieve spatiotemporal compression. (4) FlashVID \cite{fanflashvid}, which employs a spatiotemporal redundancy tree to compress tokens across inter-frame regions.

\noindent\textbf{Implementation Details.}
We evaluate our approach using two representative models: Qwen2.5-VL~\cite{bai2025qwen25vltechnicalreport} and Qwen3-VL~\cite{bai2025qwen3vltechnicalreport}. For the two models, we uniformly sample 32 frames in alignment with the FlashVID~\cite{fanflashvid} setup. Baselines adopt retention rates of $R \in \{40\%,20\%,15\%, 10\%\}$. Since the retention rate of our method dynamically varies across different videos within the same dataset depending on content, we report the average retention rate across all video samples in each dataset as the final retention rate, and take the mean across the four datasets for a fair comparison with the baselines. For Qwen2.5-VL, we adopt relative information-loss tolerance of $\epsilon \in \{0.8, 0.7, 0.63,0.38\}$. For Qwen3-VL, we adopt relative information-loss tolerance of $\epsilon \in \{0.75, 0.67, 0.60\}$. Across all experiments, we employ a unified set of hyperparameters: $K=0.7$, $\beta=0.5$. All experiments are conducted on A100 GPUs and RTX 3090 GPUs utilizing the LMMs-Eval~\cite{lmms-eval} framework. All ablation studies are conducted on Qwen2.5-VL-7B with an information-loss tolerance of $\epsilon = 0.8$. 

\subsection{Main Results}

\textbf{Results on Qwen2.5-VL.}
As shown in Tab.~\ref{tab:qwen25vl_main}, we compare AdaInfoSelector with existing token compression methods on Qwen2.5-VL-7B across different benchmarks. FastV, an inner-LLM pruning method, directly discards the remaining tokens, which inevitably leads to semantic information loss and thus results in weak performance. VisionZip extracts key visual tokens according to semantic importance, but it neglects temporal dependencies in videos. Similarly, FastVID also suffers from significant degradation under extremely aggressive compression.
In contrast, AdaInfoSelector achieves $\mathbf{96.1\%}$, $\mathbf{98.1\%}$, $\mathbf{99.0\%}$, and $\mathbf{99.8\%}$ of the vanilla model's performance under the four retention ratios, respectively. These results indicate that AdaInfoSelector achieves superior performance with fewer tokens, demonstrating the effectiveness of AdaInfoSelector.

\noindent\textbf{Results on Qwen3-VL.} As shown in Tab.~\ref{tab:qwen3vl_main}, we compare AdaInfoSelector with existing methods on Qwen3-VL-8B. AdaInfoSelector achieves superior performance across all retention tiers while preserving fewer tokens. Notably, its advantage becomes even more obvious under low retention. 
With a $\mathbf{90.3\%}$ token reduction, AdaInfoSelector retains $\mathbf{95.2\%}$ relative accuracy and outperforms FlashVID and FastVID on all four benchmarks. Its average score of 61.0 exceeds those of FlashVID and FastVID by 0.3 and 1.5 points, respectively.

\noindent\textbf{Comparison under Fixed Token Budget.} 
To further verify the effectiveness of the token selection mechanism in AdaInfoSelector, we replace our original relative information tolerance stopping criterion with a fixed Top-$K$ budget for strict alignment with the baselines. As reported in Tab.~\ref{tab:topk_qwen25vl} and Tab.~\ref{tab:topk_qwen3vl}, our method still consistently surpasses FlashVID across all fixed retention ratios on both Qwen2.5-VL-7B and Qwen3-VL-8B. In particular, at a 10\% retention ratio, our method under a fixed budget exhibits a significant advantage over the baseline, demonstrating its superior performance under low-retention conditions. This demonstrates that our core selection mechanism alone is highly effective at preserving informative visual tokens, even without dynamic budget allocation.

\begin{table}[t]
  \centering
  \caption{\textbf{Ablation study on the components and dynamic routing order of DRT.} \textbf{QR}, \textbf{SI}, and \textbf{TR} denote Query Relevance, Semantic Importance, and Temporal Redundancy, respectively. ``SI+QR+TR'' denotes a fixed routing order.}
  \label{tab:ablation_drt}
  \small
  \setlength{\tabcolsep}{3.5pt}
  \resizebox{\columnwidth}{!}{%
    \begin{tabular}{@{}l cccc cc@{}}
      \toprule
      \multirow{2}{*}{\textbf{DRT}} &
      \textbf{Video} & \textbf{Ego} & \textbf{LongVideo} & \textbf{MLVU} &
      \multicolumn{2}{c}{\textbf{Avg}} \\
      \cmidrule(lr){6-7}
      & \textbf{MME} & \textbf{Schema} & \textbf{Bench} &  &
      Score & Rel.\ Acc (\%) \\
      \midrule
      \textbf{Ours} & 57.1 & 55.5 & \textbf{57.8} & 57.9 & \textbf{57.1} & \textbf{96.1} \\
      \midrule
      w/o SI & \textbf{57.5} & 55.6 & 57.1 & 57.8 & 57.0 & 96.0 \\
      w/o QR & 57.2 & \textbf{55.7} & 56.2 & 57.7 & 56.7 & 95.5 \\
      w/o TR & 57.3 & 55.5 & 56.7 & 58.0 & 56.9 & 95.8 \\
      \midrule
      SI+QR+TR & 57.3 & 55.5 & 57.2 & \textbf{58.1} & 57.0 & 96.0 \\
      \bottomrule
    \end{tabular}%
  }
\end{table}

\subsection{Ablation Studies}
\noindent\textbf{Ablation study on DRT.} We conduct ablation studies on both the routing selection order and routing components of DRT to further validate its effectiveness. As shown in Tab.~\ref{tab:ablation_drt}, our dynamic routing order achieves the best performance across multiple benchmarks, demonstrating the effectiveness of DRT. Furthermore, to verify the contribution of each router, we evaluate by removing any router at a time. We observe that ablating any individual router leads to a consistent performance drop, which validates the effectiveness of our three-layer routing design. The results show that AdaInfoSelector achieves the best overall performance, demonstrating the necessity of all router components.

\noindent\textbf{Ablation study on $K$.}
As shown in Tab.~\ref{tab:ablation_k_ratio}, we conduct an ablation study on the hierarchical routing selection ratio $K$ in DRT, varying its value within $[0, 1.0]$. We observe that the average performance remains consistently stable when $K \in [0.1, 0.7]$. However, when $K = 0.9$, the performance exhibits a noticeable drop. Jointly considering both token retention and accuracy, we adopt $K = 0.7$ as our default setting, as it strikes an optimal trade-off between compression efficiency and performance, achieving a strong average score of 57.1 at a minimal retention ratio of 7.8\%.

\begin{table}[t]
  \caption{\textbf{Ablation study on the hyperparameter $K$.}}
  \label{tab:ablation_k_ratio}
  \centering
  \small
  \setlength{\tabcolsep}{3.8pt}
  \resizebox{\columnwidth}{!}{%
    \begin{tabular}{@{}cccccc c@{}}
      \toprule
      \multirow{2}{*}{$\mathbf{K}$} & \textbf{Retention} & \textbf{Video} & \textbf{Ego} & \textbf{LongVideo} & \textbf{MLVU} & \multirow{2}{*}{\textbf{Avg}} \\
      & \textbf{Ratio $R$} & \textbf{MME} & \textbf{Schema} & \textbf{Bench} &  & \\
      \midrule
      0.1 & 8.1\% & 57.6 & 55.7 & 56.7 & 58.6 & 57.2 \\
      0.3 & 8.3\% & 58.0 & 56.3 & 57.0 & 58.0 & 57.3 \\
      0.5 & 8.5\% & 57.5 & 55.6 & 57.6 & 58.2 & 57.2 \\
      0.7 & 7.8\% & 57.1 & 55.5 & 57.8 & 57.9 & 57.1 \\
      0.9 & 7.5\% & 57.0 & 55.3 & 57.4 & 57.1 & 56.7 \\
      \bottomrule
    \end{tabular}%
  }
\end{table}

\subsection{Efficiency Analysis}
\label{efficiency analysis}
As a visual token compression method, the ultimate goal of AdaInfoSelector is to reduce computational overhead and accelerate video inference. To validate the advantages of AdaInfoSelector over the vanilla baseline in terms of computational cost and inference latency under compression scenarios, we conduct an efficiency analysis on VideoMME using Qwen2.5-VL-7B, evaluated on a single A100 GPU. As shown in Tab.~\ref{tab:efficiency_comparison}, with a retention ratio of $R=8.4\%$, we achieve a $7.6\times$ speedup in LLM forwarding time, while preserving $95.0\%$ relative accuracy. This demonstrates that AdaInfoSelector can effectively strike a balance between efficiency and performance for video understanding.

\subsection{Visualization Analysis}
\label{visualization analysis}
\begin{figure}[t]
  \centering

  {\footnotesize
   \centering
    \textbf{Question.} What Latin texts are inscribed on the man's chest?\par
    \vspace{2pt}
   \begin{tabular}{@{}l@{\hspace{1.2em}}l@{}}
  \textbf{A. Liber Win and MrQ.}~\textcolor{green!45!black}{$\checkmark$}
    & B. Only Liber Win. \\
  C. Only MrQ. & D. None of the above.
\end{tabular}\par
  }

  \vspace{4pt}
  \includegraphics[width=0.32\linewidth]{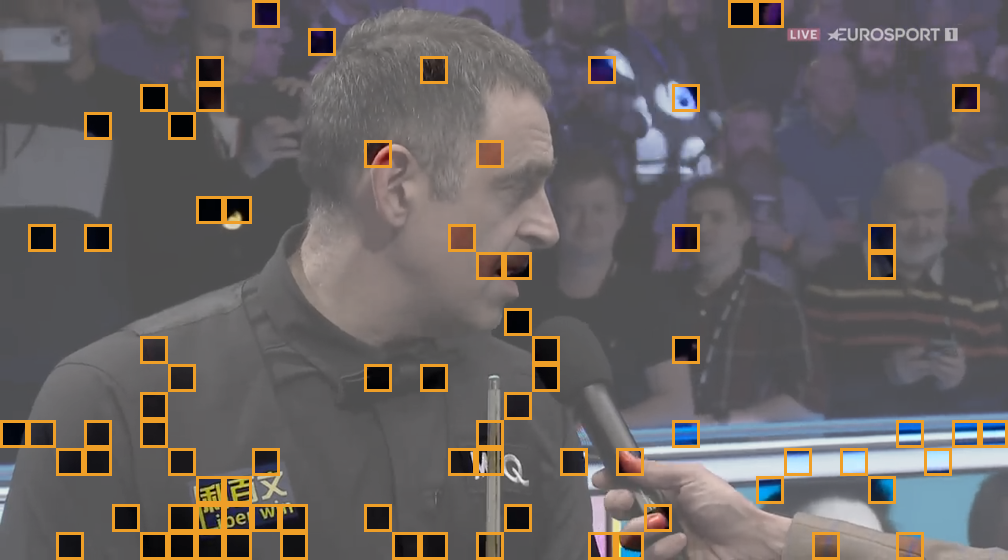}\hfill%
  \includegraphics[width=0.32\linewidth]{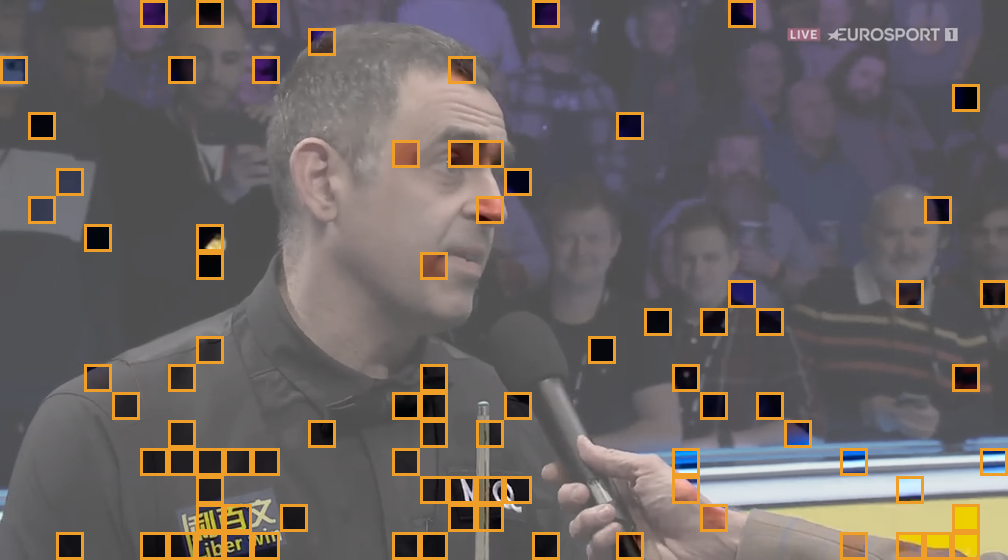}\hfill%
  \includegraphics[width=0.32\linewidth]{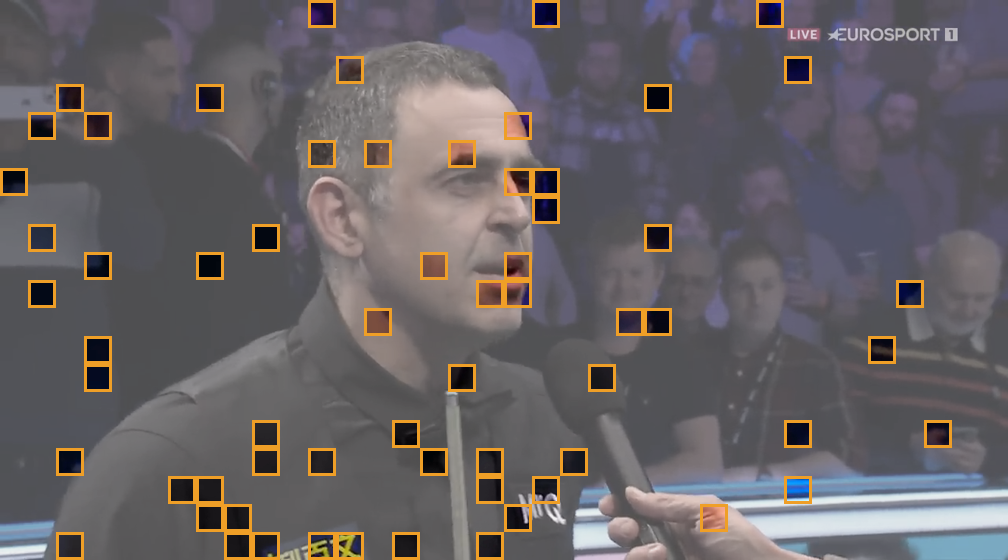}\par

  \vspace{6pt}

  {\footnotesize
  \centering
  \textbf{Question.} How many humanoid robots can be identified in the video?\par
  \vspace{2pt}
  \mbox{A.~1.\quad B.~3.\quad
    \textbf{C.~2.}~\textcolor{green!45!black}{$\checkmark$}\quad D.~4.}\par
}

  \vspace{4pt}
  \includegraphics[width=0.32\linewidth]{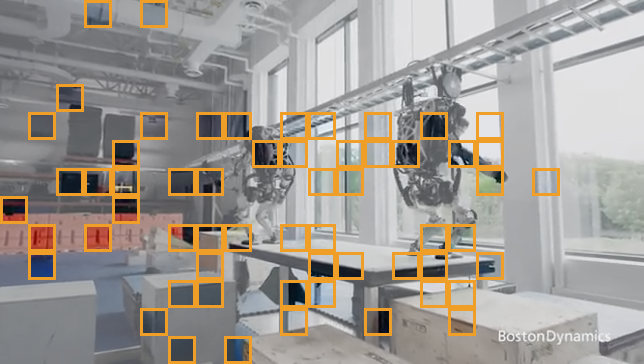}\hfill%
  \includegraphics[width=0.32\linewidth]{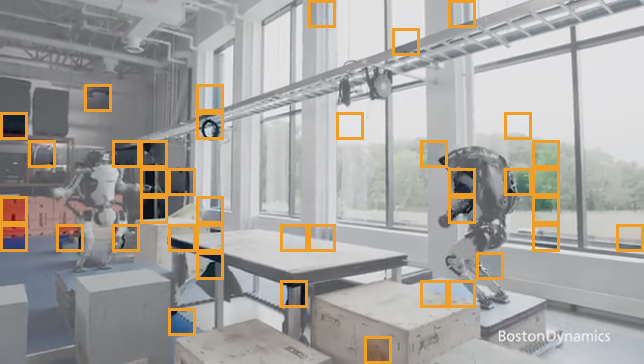}\hfill%
  \includegraphics[width=0.32\linewidth]{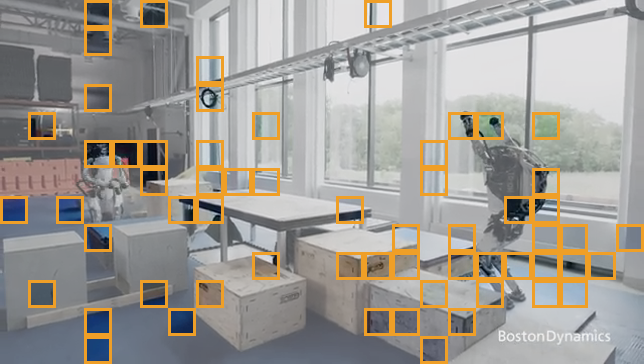}\par

  \caption{\textbf{Visualization examples of AdaInfoSelector.}
    By leveraging DRT and IAS, our method adaptively selects salient tokens
    based on rich semantic attributes and intrinsic information content,
    thereby effectively capturing key visual information.}
  \label{fig:chest_text_example}
\end{figure}

To better focus on regions of varying importance and capture key visual information in videos, we use DRT to categorize video tokens into subsets of decreasing priority, followed by IAS to greedily retain informative tokens in descending priority order. As illustrated in Fig.~\ref{fig:chest_text_example}, we visualize the selected tokens on two representative examples requiring fine-grained text recognition and multi-object counting. In the first example, our method densely concentrates tokens on the text regions inscribed on the man's shirt while filtering out the blurred audience background. In the second example, tokens are adaptively allocated to the two moving humanoid robots across frames while suppressing static indoor structures such as walls and windows. These qualitative results confirm that DRT and IAS effectively preserve task-relevant spatiotemporal cues under low token budgets, enabling accurate video understanding.

\begin{table}[t]
  \caption{Efficiency comparison of LLM forward latency and relative accuracy. Evaluations are conducted on VideoMME using a single A100 GPU.}
  \label{tab:efficiency_comparison}
  \centering
  \small
  \setlength{\tabcolsep}{4pt}
  \resizebox{\columnwidth}{!}{%
  \begin{tabular}{@{}lccc@{}}
    \toprule
    \textbf{Method} & \textbf{Retention Ratio $R$} & \textbf{LLM Forward (ms)} & \textbf{Rel.\ Acc (\%)} \\
    \midrule
    \rowcolor[gray]{0.90}
    Vanilla & 100\% & 486.6 & 100 \\
    FlashVID & 10\% & 73.9 (6.6$\times$) & 93.8 \\
    \textbf{Ours} & \textbf{8.4\%} & \textbf{63.9 (7.6$\times$)} & \textbf{95.0} \\
    \bottomrule
  \end{tabular}%
  }
\end{table}

%% file: sec/5_conclusion.tex
\section{Conclusion}

In this paper, we introduce AdaInfoSelector, a novel training-free adaptive token compression framework for video understanding. We first employ the Information-Density Dynamic Routing Tree to partition video tokens into hierarchical subsets with decreasing priorities based on the semantic attributes they satisfy while adaptively determining the attribute splitting order, and subsequently adopt Information-Theory-Guided Adaptive Selection to greedily identify a minimal representative token subset subject to hierarchical priority and information loss constraints. This process dynamically tailors the overall token budget to the intrinsic information content of each video. Extensive experiments across multiple benchmarks demonstrate that AdaInfoSelector effectively captures key information in videos, achieving superior video understanding under constrained computational budgets. In future work, we plan to extend our adaptive selection strategy to online streaming video understanding, enabling real-time, incremental token budget allocation without full-video lookahead.

\section{Acknowledgements}
This work was supported in part by the National Key R\&D Program of China under Grant 2023YFC2508704, supported in part by the National Natural Science Foundation of China under grant number 62236008 and 62521007, supported in part by the Natural Science Foundation of Beijing under grant number L251082, and supported in part by Shandong Provincial Natural Science Foundation under project ZR2025ZD01.

%% file: sec/llm_usage.tex

%% file: sec/X_suppl.tex
\clearpage
\setcounter{page}{1}
\maketitlesupplementary
\setcounter{section}{0}
\renewcommand{\thesection}{\Alph{section}}


\section{Sherman-Morrison Updates}
Following Sec.~\ref{IAS}, at each iteration, IAS selects the unselected token with the largest marginal information gain from the highest-priority non-empty tier:
\begin{equation}
    i_{t+1} = \arg\max_{i \in \mathcal{N}_{k^*} \setminus S^{(t)}} \delta_i^{(t)}, \quad S^{(t+1)} = S^{(t)} \cup \{i_{t+1}\},
    \label{eq:greedy_selection}
\end{equation}
where the scalar residual is defined as
\begin{equation}
    \delta_i^{(t)} = \mathbf{v}_i^\top \left( \mathbf{I}_d + \sum_{j \in S^{(t)}} \mathbf{v}_j \mathbf{v}_j^\top \right)^{-1} \mathbf{v}_i \in (0, 1].
    \label{eq:scalar_residual}
\end{equation}
To avoid repeated matrix inversion at each step, we leverage the Sherman--Morrison rank-one update formula~\cite{sherman1950adjustment} to construct an update vector $\mathbf{q}_{t+1} \in \mathbb{R}^d$. Specifically, let the regularized covariance matrix at step $t$ be
\begin{equation}
    \mathbf{A}_t = \mathbf{I}_d + \sum_{j \in S^{(t)}} \mathbf{v}_j \mathbf{v}_j^\top.
\end{equation}
Upon adding the newly selected token $i_{t+1}$, the matrix satisfies the rank-one update $\mathbf{A}_{t+1} = \mathbf{A}_t + \mathbf{v}_{i_{t+1}} \mathbf{v}_{i_{t+1}}^\top$. We have the general Sherman-Morrison formula:
\begin{equation}
    (\mathbf{A} + \mathbf{u}\mathbf{w}^\top)^{-1} = \mathbf{A}^{-1} - \frac{\mathbf{A}^{-1}\mathbf{u}\mathbf{w}^\top\mathbf{A}^{-1}}{1 + \mathbf{w}^\top\mathbf{A}^{-1}\mathbf{u}}.
\end{equation}
Setting $\mathbf{A} = \mathbf{A}_t$ and $\mathbf{u} = \mathbf{w} = \mathbf{v}_{i_{t+1}}$, and substituting $\delta_{i_{t+1}}^{(t)} = \mathbf{v}_{i_{t+1}}^\top \mathbf{A}_t^{-1} \mathbf{v}_{i_{t+1}}$, we obtain
\begin{equation}
    \mathbf{A}_{t+1}^{-1} = \mathbf{A}_t^{-1} - \frac{\mathbf{A}_t^{-1} \mathbf{v}_{i_{t+1}} \mathbf{v}_{i_{t+1}}^\top \mathbf{A}_t^{-1}}{1 + \delta_{i_{t+1}}^{(t)}}.
\end{equation}
Defining the rank-one update vector as
\begin{equation}
    \mathbf{q}_{t+1} = \frac{1}{\sqrt{1 + \delta_{i_{t+1}}^{(t)}}}\,\mathbf{A}_t^{-1} \mathbf{v}_{i_{t+1}},
\end{equation}
the inverse update can be written compactly as $\mathbf{A}_{t+1}^{-1} = \mathbf{A}_t^{-1} - \mathbf{q}_{t+1} \mathbf{q}_{t+1}^\top$. Expanding this recurrence from $\mathbf{A}_0^{-1} = \mathbf{I}_d$ yields $\mathbf{A}_t^{-1} = \mathbf{I}_d - \sum_{\tau=1}^{t} \mathbf{q}_\tau \mathbf{q}_\tau^\top$. Substituting this expansion back into the definition of $\mathbf{q}_{t+1}$ eliminates the need to explicitly compute $\mathbf{A}_t^{-1}$:
\begin{equation}
    \mathbf{q}_{t+1} = \frac{1}{\sqrt{1 + \delta_{i_{t+1}}^{(t)}}} \left[ \mathbf{v}_{i_{t+1}} - \sum_{\tau=1}^{t} \left(\mathbf{q}_\tau^\top \mathbf{v}_{i_{t+1}}\right) \mathbf{q}_\tau \right].
    \label{eq:q_update}
\end{equation}
In particular, when $t = 0$, the summation term is empty. Since the feature vectors are $\ell_2$-normalized such that $\delta_{i_1}^{(0)} = \|\mathbf{v}_{i_1}\|_2^2 = 1$, the initial update vector is $\mathbf{q}_1 = \frac{1}{\sqrt{2}}\,\mathbf{v}_{i_1}$.

Subsequently, for all remaining candidate tokens, substituting the inverse update into $\delta_i^{(t+1)} = \mathbf{v}_i^\top \mathbf{A}_{t+1}^{-1} \mathbf{v}_i$ yields:
\begin{equation}
\begin{aligned}
    \delta_i^{(t+1)} &= \mathbf{v}_i^\top \left( \mathbf{A}_t^{-1} - \mathbf{q}_{t+1}\mathbf{q}_{t+1}^\top \right) \mathbf{v}_i \\
    &= \underbrace{\mathbf{v}_i^\top \mathbf{A}_t^{-1} \mathbf{v}_i}_{\delta_i^{(t)}} - (\mathbf{v}_i^\top \mathbf{q}_{t+1})(\mathbf{q}_{t+1}^\top \mathbf{v}_i) \\
    &= \delta_i^{(t)} - \left(\mathbf{v}_i^\top \mathbf{q}_{t+1}\right)^2.
\end{aligned}
\label{eq:residual_update}
\end{equation}

\section{Experimental Settings}
\label{Experimental settings}

\subsection{Evaluation Benchmarks}
\label{Evaluation benchmarks}

\textbf{VideoMME.}  VideoMME~\cite{videoMME} consists of 900 videos and 2,700 high-quality manually annotated question-answer pairs. The video durations range from 11 seconds to 1 hour, covering six major visual domains and 30 fine-grained subdomains, which substantially enhances the diversity and generalizability of the evaluation scenarios. The questions are designed to cover 12 different task types.

\noindent\textbf{MLVU.}  
MLVU~\cite{zhou2025mlvu} is a multi-task benchmark specifically designed to evaluate the long-video understanding capabilities of Multimodal Large Language Models. It comprises 1,730 videos and 3,102 question-answer pairs, with video durations ranging from 3 minutes to over 2 hours.

\noindent\textbf{LongVideoBench.}  LongVideoBench~\cite{wu2024longvideobench} contains 3,763 web videos of up to one hour in length, together with their corresponding subtitles. The videos are grouped into four duration ranges. The dataset covers 17 fine-grained categories and is specifically designed to evaluate the long-term multimodal understanding capabilities of MLLMs.

\noindent\textbf{EgoSchema.}  EgoSchema~\cite{mangalam2023egoschema} provides over 5,000 human-curated multiple-choice question-answer pairs derived from more than 250 hours of real-world videos. By capturing a diverse range of natural human activities and behaviors, this benchmark requires deep comprehension of temporal contexts.
\subsection{Details of Compared Baselines}
\label{Details of Compared Baselines}
All experiments of our method are conducted on Qwen2.5-VL~\cite{bai2025qwen25vltechnicalreport} and Qwen3-VL~\cite{bai2025qwen3vltechnicalreport}. The evaluation is performed on A100 GPUs and RTX 3090 GPUs using the LMMs-Eval framework. For all baseline methods, we conduct comparisons under LMMs-Eval framework to ensure fairness. For the performance of FlashVID~\cite{fanflashvid} and other baselines on Qwen2.5-VL-7B, we cite the results from FlashVID. It is worth noting that FlashVID has already declared that it has implemented FastV~\cite{FASTV}, VisionZip~\cite{yang2025visionzip}, and FastVID~\cite{shenfastvid} in LMMs-Eval, following their official implementations. Therefore, we are certain that the experimental settings are completely consistent. For the missing results on other models, including Qwen3-VL, we reproduce the results using the official code repository, ensuring a reasonable and consistent comparison environment.
\subsection{Inner-LLM Pruning}
The hybrid visual compression framework achieves a better trade-off between efficiency and performance by ensuring that sufficient visual tokens are fed into the LLM~\cite{shao2025innerpruning, fanflashvid}. Therefore, we adopt this design and further perform inner-LLM compression after before-LLM compression. 

To ensure a fair comparison with baselines that compress visual tokens only before the LLM, we follow the token budget alignment strategy of FlashVID~\cite{fanflashvid} and match the average number of visual tokens $\bar{R}$ processed per Transformer layer. Specifically, let $M$ denote the number of visual tokens entering the LLM, $K$ be the pruning layer index, $L$ be the total number of LLM layers, and $R$ be the remaining visual tokens after inner-LLM pruning, with the expansion factor defined as $f_e = M / \bar{R}$. The first $K$ layers process all $M$ visual tokens, and the remaining $L-K$ layers process $R$ visual tokens
after pruning. The layer-wise token budget satisfies:
\begin{equation}
    \bar{R}L = MK + R(L - K).
\end{equation}
After applying inner-LLM pruning at layer $K$ with pruning ratio $r = R / M = \frac{L - f_e K}{f_e(L - K)}$, the effective average number of tokens across all LLM layers is scaled by a factor of $1 / f_e$ relative to $M$ (i.e., $\bar{R} = 0.8M$ for $f_e = 1.25$). For the specific inner-LLM pruning settings, we follow FlashVID~\cite{fanflashvid} by setting the pruning layer to $K=20$, the expansion factor to $f_e=1.25$, and the inner-LLM pruning ratio to $r=0.3$ for Qwen2.5-VL-7B and Qwen3-VL-2B, while setting $K=28$, $f_e=1.25$, and $r=0.1$ for Qwen3-VL-8B and Qwen2.5-VL-3B. 

For our hybrid compression method, we compute the final overall retention rate by taking the equal-weighted average of the LLM-input retention rates across the four benchmarks and dividing it by $f_e = 1.25$.

\begin{table*}[t]
\centering
\caption{\textbf{Comparison between adaptive and fixed token budgets.} Retention rates are averaged across all samples per benchmark on Qwen2.5-VL-7B. \textbf{Ours} denotes the adaptive budget strategy. ``Fixed Budget'' only replaces our stopping criterion with a fixed token count.}
\label{tab:adaptive_vs_fixed}
\vspace{4pt}
\small
\newcolumntype{Y}{>{\centering\arraybackslash}X}
\begin{tabularx}{\textwidth}{l Y Y Y Y Y Y Y}
\toprule
\multirow{2}{*}{\textbf{Method}} & \textbf{Retention} & \multirow{2}{*}{\textbf{VideoMME}} & \multirow{2}{*}{\textbf{EgoSchema}} & \textbf{LongVideo} & \multirow{2}{*}{\textbf{MLVU}} & \multicolumn{2}{c}{\textbf{Avg}} \\
\cmidrule(lr){7-8}
 & \textbf{Ratio $R$} & & & \textbf{Bench} & & Score & Rel. Acc (\%) \\
\midrule
\rowcolor[gray]{0.90}
Vanilla & 100\% & 61.3 & 58.3 & 58.9 & 59.2 & 59.4 & 100.0 \\
\midrule
Fixed Budget & 18.0\% & \textbf{60.0} & \textbf{57.2} & 58.3 & \textbf{59.4} & 58.7 & 98.8 \\
\rowcolor{green!10}
\textbf{Ours} & 18.0\% & \textbf{60.0} & 57.1 & \textbf{58.6} & 59.3 & \textbf{58.8} & \textbf{99.0} \\
\midrule
Fixed Budget & 13.3\% & 59.2 & \textbf{56.9} & 57.6 & 58.7 & 58.1 & 97.8 \\
\rowcolor{green!10}
\textbf{Ours} & 13.3\% & \textbf{59.3} & 56.8 & \textbf{57.8} & \textbf{59.3} & \textbf{58.3} & \textbf{98.1} \\
\midrule
Fixed Budget & 7.8\% & \textbf{57.5} & \textbf{55.5} & 57.3 & \textbf{58.0} & \textbf{57.1} & \textbf{96.1} \\
\rowcolor{green!10}
\textbf{Ours} & 7.8\% & 57.1 & \textbf{55.5} & \textbf{57.8} & 57.9 & \textbf{57.1} & \textbf{96.1} \\
\bottomrule
\end{tabularx}
\end{table*}

\section{Additional Experimental Results}
\label{Additional Experimental results}

\subsection{Additional Ablation Studies}

\paragraph{Ablation study on adaptive budget.}   To verify the effectiveness of adaptive budgeting over fixed budgeting, we conduct an ablation study on Qwen2.5-VL-7B by matching the final average retention ratios. Both variants employ the exact same token selection mechanism and differ only in their stopping criteria, which means one terminates upon meeting a prescribed relative information-loss tolerance $\epsilon$, while the other stops once a fixed budget of Top-$K$ tokens is selected. As shown in Tab.~\ref{tab:adaptive_vs_fixed}, adaptive budgeting consistently matches or outperforms fixed budgeting at matched retention ratios, with more pronounced gains on long-video benchmarks such as LongVideoBench (+0.5 at 7.8\% retention) and MLVU (+0.6 at 13.3\% retention), where video complexity and information density vary substantially across samples.

\noindent\textbf{Additional ablation study on DRT.}     To verify the impact of the DRT module on adaptive selection, we conduct an ablation study by removing it. As shown in Tab.~\ref{tab:ablation_drt_MODULE}, removing DRT leads to a significant performance drop, demonstrating its effectiveness.

\begin{table}[h]
\centering
\caption{\textbf{Ablation study on the DRT module on Qwen2.5-VL-7B ($\epsilon=0.8$).} The results validate DRT's effectiveness.}
\label{tab:ablation_drt_MODULE}
\vspace{4pt}
\resizebox{\columnwidth}{!}{%
\begin{tabular}{l c c c c c c}
\toprule
\multirow{2}{*}{\textbf{Method}} & \textbf{VideoMME} & \textbf{EgoSchema} & \textbf{LongVideo} & \textbf{MLVU} & \multicolumn{2}{c}{\textbf{Avg}} \\
\cmidrule(lr){6-7}
 & & & \textbf{Bench} & & Score & Rel. Acc (\%) \\
\midrule
w/o DRT & 57.1 & 55.4 & 56.6 & 57.6 & 56.7 & 95.5 \\
Ours & \textbf{57.1} & \textbf{55.5} & \textbf{57.8} & \textbf{57.9} & \textbf{57.1} & \textbf{96.1} \\
\bottomrule
\end{tabular}%
}
\end{table}

\begin{figure}[t]
    \centering
    \includegraphics[width=0.95\linewidth]{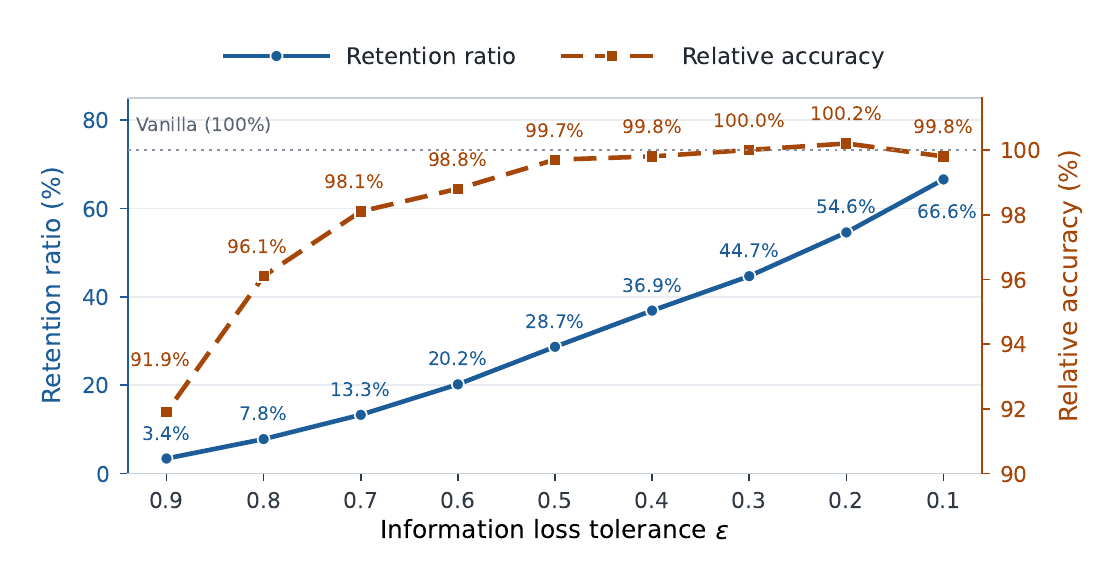}
    \caption{Sensitivity analysis of information loss tolerance $\epsilon$. It can be observed that as $\epsilon$ decreases, both the relative performance and retention ratio progressively increase. This indicates that $\epsilon$ effectively controls the retention ratio, thereby influencing overall performance.}
    \label{fig:epsilon}
\end{figure}

\noindent\textbf{Sensitivity analysis on the information-loss tolerance $\epsilon$\@.} To investigate how the relative information-loss tolerance $\epsilon$ impacts retention ratio and accuracy, we vary $\epsilon$ from $0.1$ to $0.9$ on Qwen2.5-VL-7B across all four benchmarks. As reported in Fig.~\ref{fig:epsilon}, as \(\epsilon\) decreases, the retention ratio increases monotonically. Relative accuracy improves overall and remains close to the vanilla baseline for \(\epsilon\in[0.1,0.5]\). At $\epsilon = 0.5$, the relative performance reaches 99.7\% with a retention rate of 28.7\%, indicating near-lossless performance, whereas it remains stable across the range of $\epsilon \in [0.1, 0.5]$.

\noindent\textbf{Ablation study on $\beta$.}
As illustrated in Tab.~\ref{tab:beta_sensitivity}, we conduct an ablation study on the fusion coefficient $\beta$ of IAS across all benchmarks. The hyperparameter $\beta$ controls the fusion ratio between the selected set and the remaining tokens. Specifically, we evaluate $\beta$ within the range of $(0, 1)$. The empirical results indicate that the overall performance peaks around $\beta = 0.5$.

\begin{table}[t]
  \centering
  \caption{Ablation study on $\beta$, which controls the fusion ratio.}
  \label{tab:beta_sensitivity}
  \resizebox{\linewidth}{!}{
  \begin{tabular}{lcccccc}
    \toprule
    \multirow{2}{*}{\textbf{$\boldsymbol{\beta}$}} & \multirow{2}{*}{\textbf{VideoMME}} & \multirow{2}{*}{\textbf{EgoSchema}} & \textbf{LongVideo} & \multirow{2}{*}{\textbf{MLVU}} & \multicolumn{2}{c}{\textbf{Avg}} \\
    \cmidrule(lr){6-7}
     & & & \textbf{Bench} & & \textbf{Score} & \textbf{Rel. Acc (\%)} \\
    \midrule
    0.1 & 56.3 & 55.6 & 57.4 & 57.6 & 56.7 & 95.5 \\
    0.3 & 56.9 & 55.7 & 57.3 & 57.6 & 56.9 & 95.8 \\
    \textbf{0.5} & 57.1 & 55.5 & \textbf{57.8} & \textbf{57.9} & \textbf{57.1} & \textbf{96.1} \\
    0.7 & \textbf{57.7} & 55.6 & 56.7 & 57.5 & 56.9 & 95.8 \\
    0.9 & 57.5 & 55.5 & 55.6 & 57.1 & 56.4 & 94.9 \\
    \bottomrule
  \end{tabular}
  }
\end{table}

\subsection{Experimental Results on More Models}
\paragraph{Results on Qwen2.5-VL-3B.} We further conduct performance comparisons on Qwen2.5-VL-3B with $\epsilon \in \{0.76, 0.67, 0.6\}$. As shown in Tab.~\ref{tab:main_comparison}, our method also achieves excellent performance on this smaller model.
\begin{table*}[t]
  \centering
  \caption{Performance comparison on Qwen2.5-VL-3B.}
  \label{tab:main_comparison}
  \resizebox{\textwidth}{!}{
  \begin{tabular}{llccccccccc}
    \toprule
    \multirow{2}{*}{\textbf{Method}} & \textbf{Retention} & \multicolumn{4}{c}{\textbf{VideoMME}} & \multirow{2}{*}{\textbf{EgoSchema}} & \textbf{LongVideo} & \multirow{2}{*}{\textbf{MLVU}} & \multicolumn{2}{c}{\textbf{Avg}} \\
    \cmidrule(lr){3-6} \cmidrule(lr){10-11}
     &  \textbf{Ratio $R$}& \textbf{Short} & \textbf{Medium} & \textbf{Long} & \textbf{Overall} & & \textbf{Bench} & & \textbf{Score} & \textbf{Rel. Acc (\%)} \\
    \midrule
    \rowcolor[gray]{0.90}
    Vanilla & 100\% & 68.4 & 57.3 & 46.9 & 57.6 & 54.8 & 54.1 & 60.2 & 56.7 & 100.0 \\
    \midrule
    FlashVID & 20\% & 66.2 & \textbf{56.2} & 46.6 & 56.3 & 51.9 & 52.7 & \textbf{58.2} & 54.8 & 96.6 \\
    \rowcolor{green!10} \textbf{Ours} & \textbf{19.4\%} & \textbf{67.2} & 55.2 & \textbf{47.8} & \textbf{56.7} & \textbf{52.4} & \textbf{53.7} & 57.2 & \textbf{55.0} & \textbf{97.0} \\
    \midrule
    FlashVID & 15\% & 65.8 & 54.2 & \textbf{47.1} & 55.7 & 50.7 & 52.7 & \textbf{57.6} & 54.2 & 95.6 \\
    \rowcolor{green!10} \textbf{Ours} & \textbf{14.4\%} & \textbf{66.6} & \textbf{54.8} & \textbf{47.1} & \textbf{56.1} & \textbf{51.3} & \textbf{53.2} & 56.4 & \textbf{54.3} & \textbf{95.8} \\
    \midrule
    FlashVID & 10\% & 65.1 & 52.4 & \textbf{47.4} & 55.0 & 49.6 & \textbf{52.6} & \textbf{57.1} & \textbf{53.6} & \textbf{94.5} \\
    \rowcolor{green!10} \textbf{Ours} & \textbf{9.2\%} & \textbf{65.6} & \textbf{53.9} & 46.4 & \textbf{55.3} & \textbf{50.0} & 52.4 & 56.6 & \textbf{53.6} & \textbf{94.5} \\
    \bottomrule
  \end{tabular}
  }
\end{table*}

\noindent\textbf{Results on Qwen3-VL-2B.}   We also compare our method against FlashVID~\cite{fanflashvid} on Qwen3-VL-2B across three retention ratios controlled by $\epsilon \in \{0.7, 0.6, 0.54\}$. As shown in Tab.~\ref{tab:comparison_2}, our approach consistently demonstrates superior performance over the baseline.
\begin{table*}[t]
  \centering
  \vspace{15pt}
  \caption{Performance comparison on Qwen3-VL-2B.}
  \label{tab:comparison_2}
  \resizebox{\textwidth}{!}{
  \begin{tabular}{lcccccccccc}
    \toprule
    \multirow{2}{*}{\textbf{Method}} & \textbf{Retention} & \multicolumn{4}{c}{\textbf{VideoMME}} & \multirow{2}{*}{\textbf{EgoSchema}} & \textbf{LongVideo} & \multirow{2}{*}{\textbf{MLVU}} & \multicolumn{2}{c}{\textbf{Avg}} \\
    \cmidrule(lr){3-6} \cmidrule(lr){10-11}
     & \textbf{Ratio $R$} & \textbf{Short} & \textbf{Medium} & \textbf{Long} & \textbf{Overall} & & \textbf{Bench} & & \textbf{Score} & \textbf{Rel. Acc (\%)} \\
    \midrule
    \rowcolor[gray]{0.90}
    Vanilla & 100\% & 70.2 & 54.6 & 47.9 & 57.6 & 54.7 & 53.6 & 58.6 & 56.1 & 100.0 \\
    \midrule
    FlashVID & 20\% & 66.6 & 52.2 & 45.2 & 54.7 & 52.2 & \textbf{53.1} & \textbf{54.1} & 53.5 & 95.4 \\
    \rowcolor{green!10} \textbf{Ours} & \textbf{18.8\%} & \textbf{68.1} & \textbf{52.8} & \textbf{45.9} & \textbf{55.6} & \textbf{53.3} & 53.0 & 53.0 & \textbf{53.7} & \textbf{95.7} \\
    \midrule
    FlashVID & 15\% & 66.4 & 50.8 & \textbf{47.0} & 54.7 & 51.8 & 52.1 & \textbf{53.9} & 53.1 & 94.7 \\
   \rowcolor{green!10} \textbf{Ours}& \textbf{14.3\%} & \textbf{68.0} & \textbf{51.4} & 46.0 & \textbf{55.1} & \textbf{52.7} & \textbf{52.8} & 53.3 & \textbf{53.5} & \textbf{95.4} \\
    \midrule
    FlashVID & 10\% & 65.2 & 51.1 & \textbf{46.3} & 54.2 & 50.5 & 51.4 & 52.7 & 52.2 & 93.0 \\
    \rowcolor{green!10} \textbf{Ours} & \textbf{8.8\%} & \textbf{66.1} & \textbf{51.2} & 45.6 & \textbf{54.3} & \textbf{52.1} & \textbf{51.5} & \textbf{52.9} & \textbf{52.7} & \textbf{93.9} \\
    \bottomrule
  \end{tabular}
  }
\end{table*}

\subsection{Long-Context Evaluation}
To evaluate the capability of AdaInfoSelector to handle longer video contexts, we increase the number of input frames to $5\times$ and $10\times$ by adjusting the retention ratio accordingly. As shown in Tab.~\ref{tab:longer_context}, AdaInfoSelector outperforms FlashVID under both the $5\times$ and $10\times$ settings and achieves substantial improvements over the vanilla baseline. These results demonstrate that AdaInfoSelector can effectively process longer temporal contexts under constrained computational budgets, enabling stronger performance in more complex video understanding scenarios.

\begin{table*}[t]
  \centering
  
  \caption{{Long-context evaluation on Qwen2.5-VL-7B}. 
  The number of input frames is increased to $5\times$ and $10\times$ of the vanilla setting.
  The best results are highlighted in \textbf{bold}.}
  \label{tab:longer_context}
  \resizebox{\textwidth}{!}{
  \begin{tabular}{lcccccccc}
    \toprule
    \multirow{2}{*}{\textbf{Method}} & \multirow{2}{*}{\textbf{\#Frames}} & \textbf{Retention} & \multirow{2}{*}{\textbf{VideoMME}} & \multirow{2}{*}{\textbf{EgoSchema}} & \textbf{LongVideo} & {\textbf{MLVU}} & \multicolumn{2}{c}{\textbf{Avg}} \\
    \cmidrule(lr){8-9}
     & & \textbf{Ratio $R$} & & & \textbf{Bench} & \textbf{dev}& \textbf{Score} & \textbf{Rel. Acc (\%)} \\
    \midrule
    \rowcolor[gray]{0.90}
    Vanilla & 16 (1$\times$) & 100\% & 57.0 & 55.6 & 56.9 & 55.7 & 56.3 & 100.0 \\
    \midrule
    FlashVID & 80 (5$\times$) & 20\% & 62.4 & \textbf{58.6} & 58.9 & 61.2 & 60.3 & 107.1 \\
    \rowcolor{green!10} \textbf{Ours} & 80 (5$\times$) & \textbf{19.0\%} & \textbf{62.7} & 58.3 & \textbf{59.8} & \textbf{62.5} & \textbf{60.8} & \textbf{108.0} \\
    \midrule
    FlashVID & 160 (10$\times$) & 10\% & 62.4 & \textbf{59.5} & \textbf{58.9} & 63.9 & 61.2 & 108.7 \\
   \rowcolor{green!10} \textbf{Ours} & 160 (10$\times$) & \textbf{8.0\%} & \textbf{62.7} & 59.0 & 58.6 & \textbf{65.2} & \textbf{61.4} & \textbf{109.1} \\
    \bottomrule
  \end{tabular}
  }
\end{table*}

\subsection{More Visualization Analysis}
\begin{figure*}[t]
  \centering
  \small

  \newcommand{\keyhl}[1]{\setlength{\fboxsep}{1.5pt}\colorbox{orange!22}{#1}}

  \begin{minipage}{0.88\textwidth}
    \centering
    \textbf{Query:} What \keyhl{color is the spoon} used for mixing in the video?\\[2.5pt]
    \textbf{B. Pink.}~\textcolor{green!45!black}{$\checkmark$}\\[4pt]
    \includegraphics[width=0.325\linewidth]{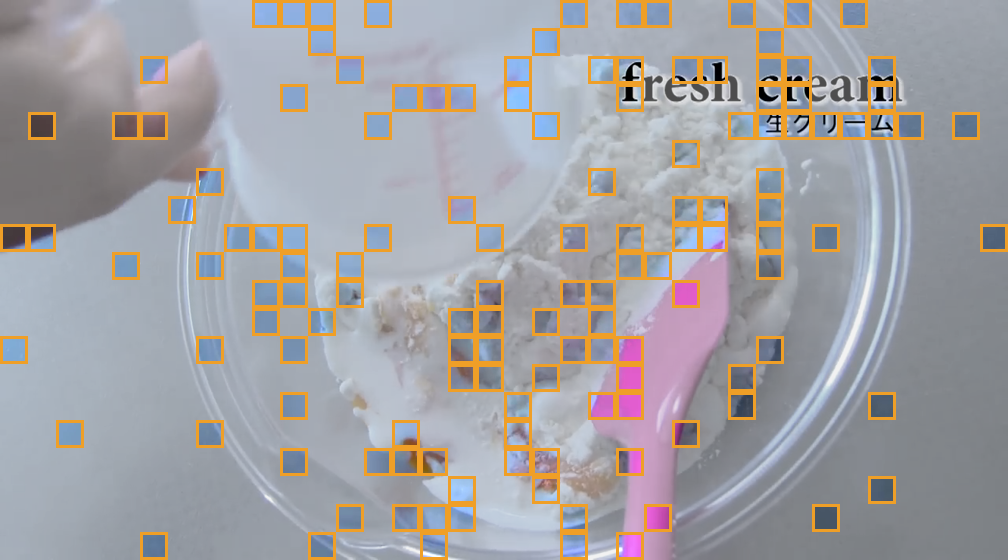}\hfill%
    \includegraphics[width=0.325\linewidth]{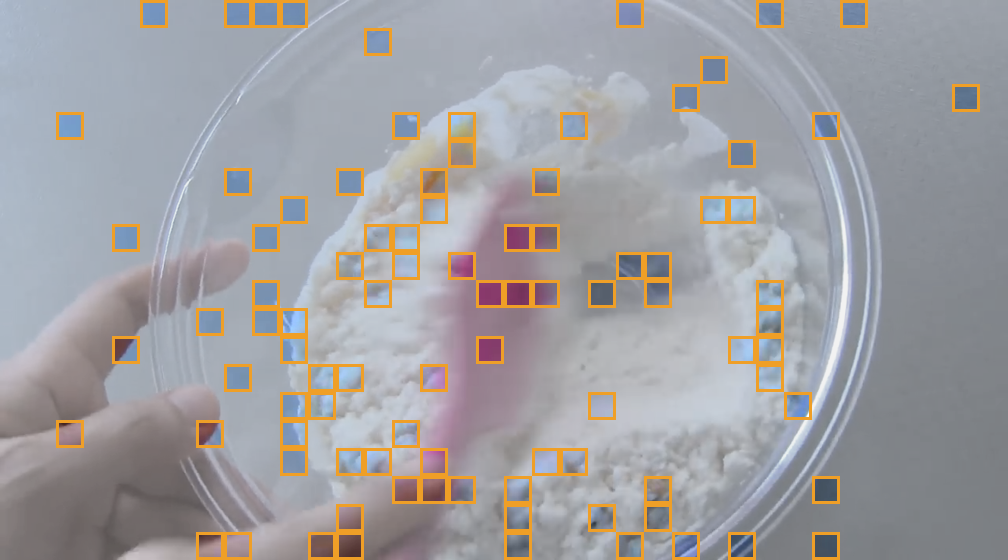}\hfill%
    \includegraphics[width=0.325\linewidth]{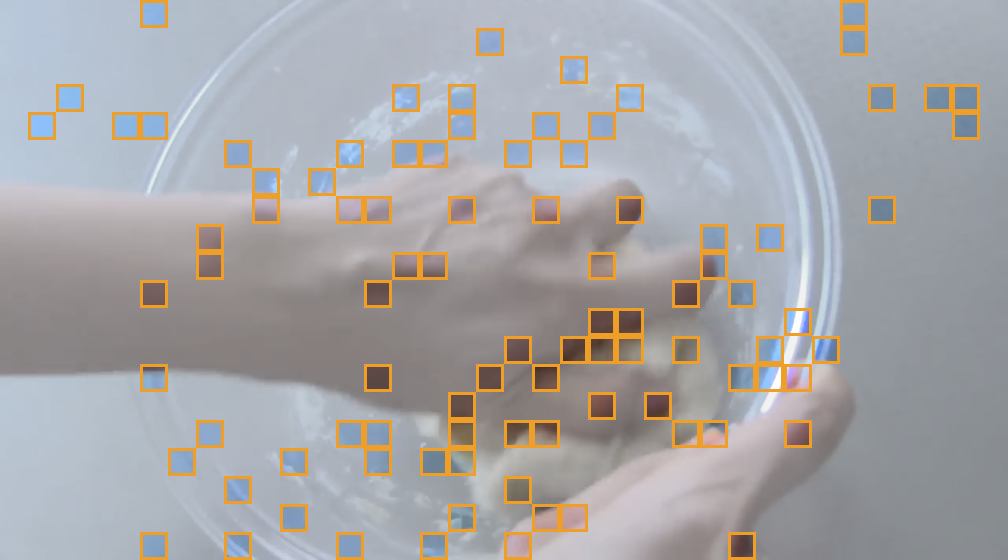}
  \end{minipage}

  \vspace{20pt}

  \begin{minipage}{0.88\textwidth}
    \centering
    \textbf{Query:} What is the \keyhl{position of the ring} which the woman is wearing?\\[2.5pt]
    \textbf{C. On the ring finger of the left hand.}~\textcolor{green!45!black}{$\checkmark$}\\[4pt]
    \includegraphics[width=0.325\linewidth]{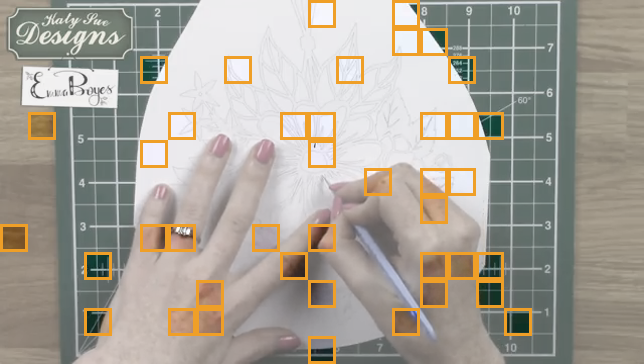}\hfill%
    \includegraphics[width=0.325\linewidth]{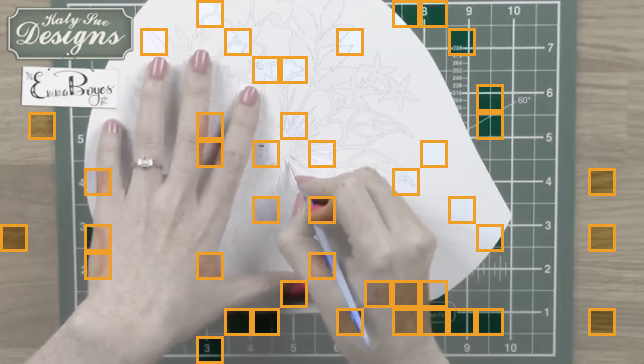}\hfill%
    \includegraphics[width=0.325\linewidth]{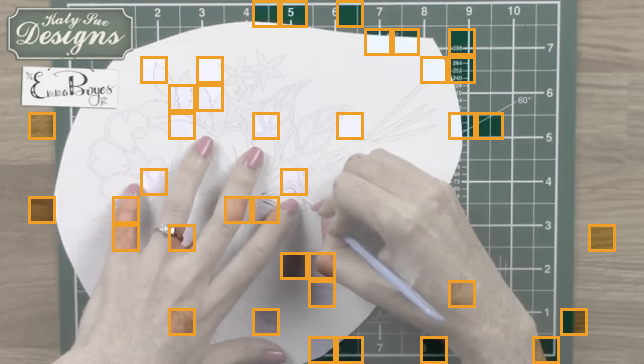}
  \end{minipage}

   \vspace{20pt}

  \begin{minipage}{0.88\textwidth}
    \centering
    \textbf{Query:} According to the video, \keyhl{which statement is correct}?\\[2.5pt]
    \textbf{B. NQ8 AI Gen3 is capable of achieving super-resolution for video imagery.}~\textcolor{green!45!black}{$\checkmark$}\\[4pt]
    \includegraphics[width=0.325\linewidth]{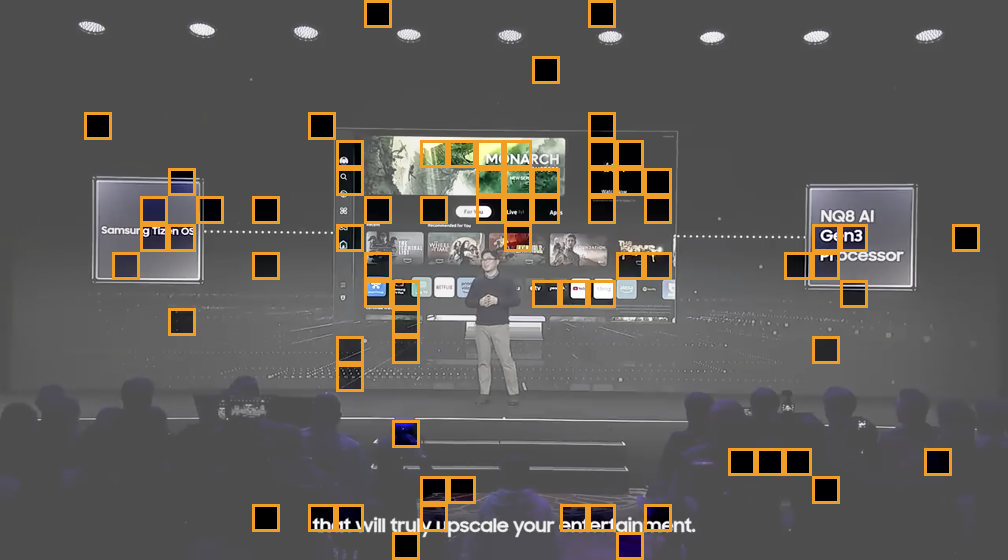}\hfill%
    \includegraphics[width=0.325\linewidth]{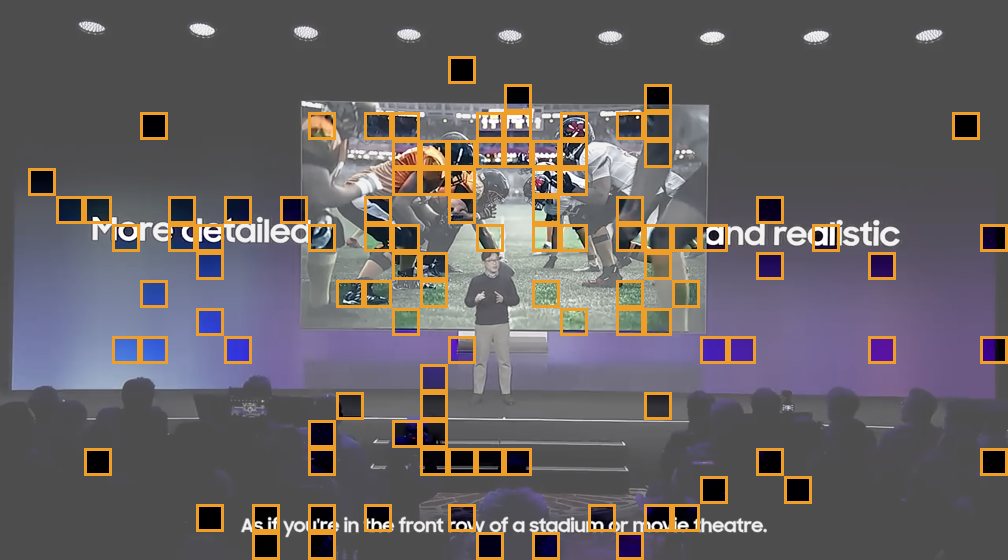}\hfill%
    \includegraphics[width=0.325\linewidth]{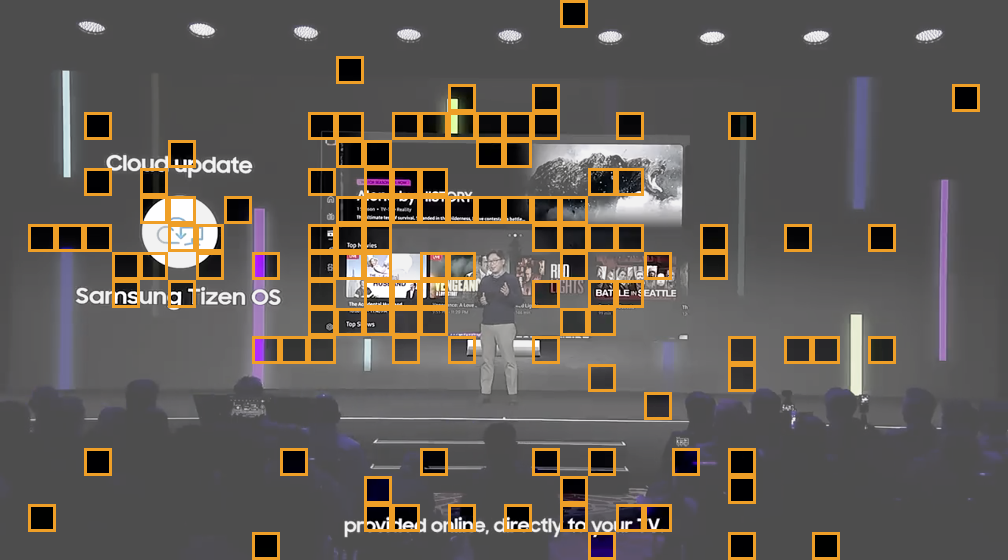}
  \end{minipage}
  
  \vspace{20pt}
  
  \begin{minipage}{0.88\textwidth}
    \centering
    \textbf{Query:} In the blue background PPT, \keyhl{what appears on the screen} after mentioning `look at it and it's like oh yeah they'?\\[2.5pt]
    \textbf{A. A red airplane appears, with two lines of English text below it.}~\textcolor{green!45!black}{$\checkmark$}\\[4pt]
    \includegraphics[width=0.325\linewidth]{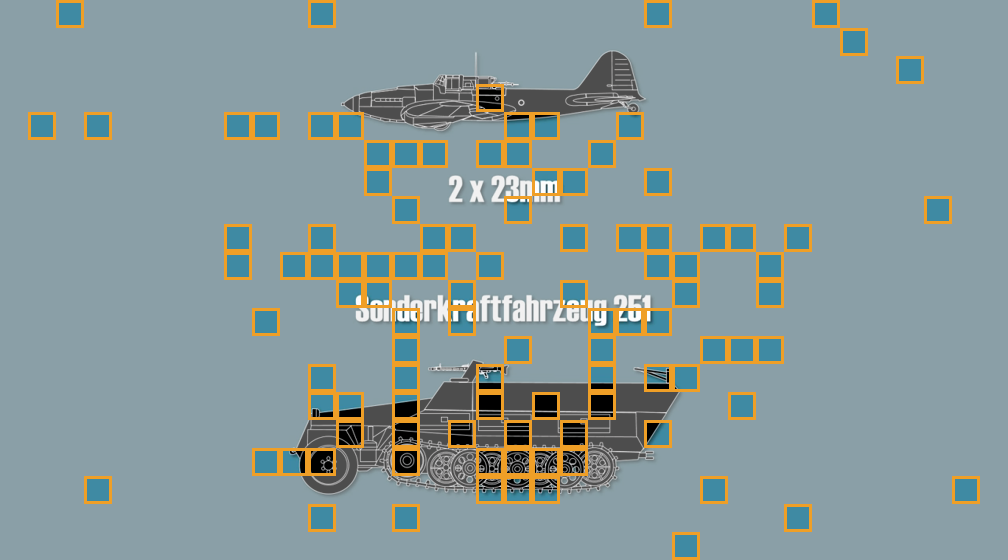}\hfill%
    \includegraphics[width=0.325\linewidth]{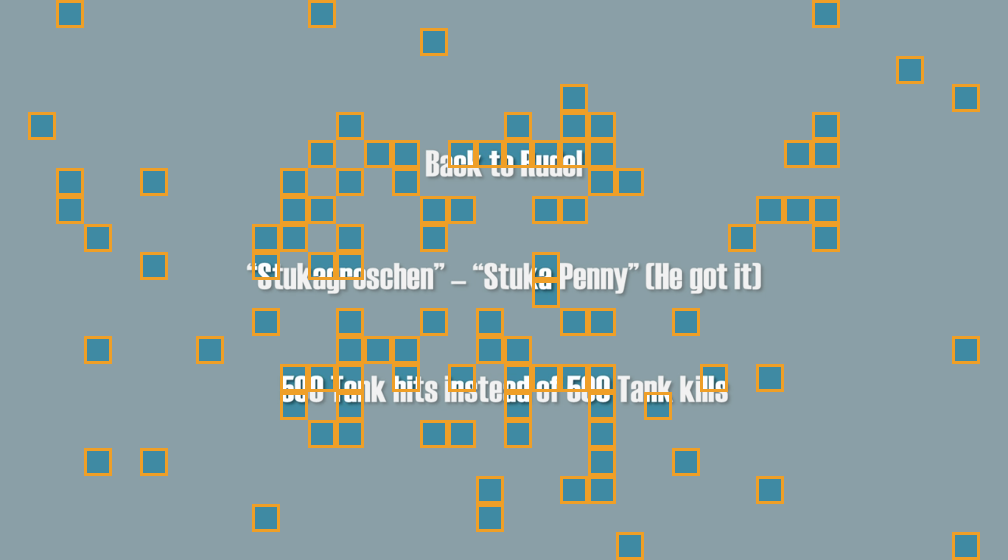}\hfill%
    \includegraphics[width=0.325\linewidth]{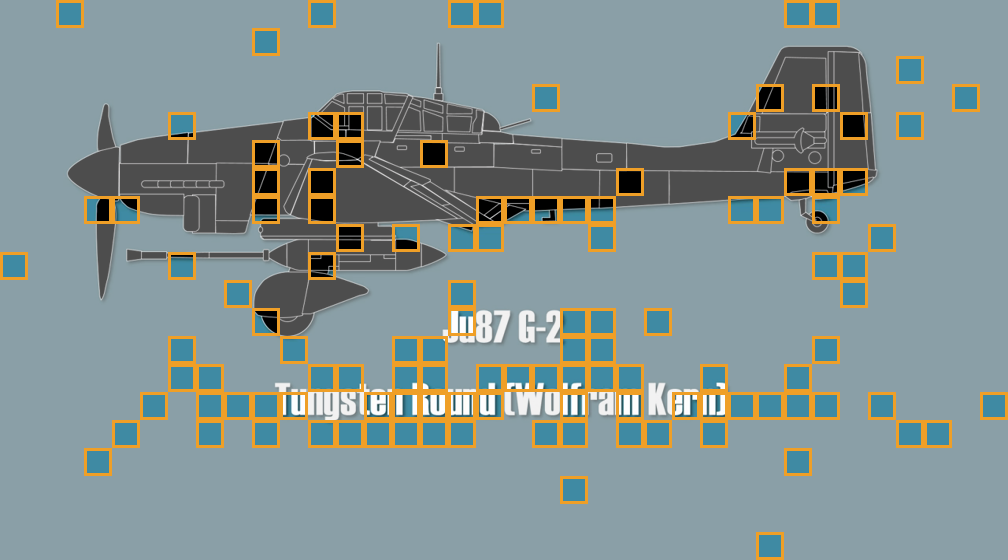}
  \end{minipage}

  \caption{\textbf{Visualization examples of AdaInfoSelector.}
    By leveraging DRT and IAS, our method adaptively selects salient tokens based on semantic richness and information content, effectively capturing key visual cues.}
  \label{fig:vis_examples}
\end{figure*}

As illustrated by the visualization results in Fig. \ref{fig:vis_examples}, AdaInfoSelector successfully captures critical semantic information in videos, achieving better video understanding, which demonstrates the effectiveness of DRT and IAS.

\section{Additional Discussions}
\label{Additional Discussions}
\subsection{Limitations}
In this work, we primarily focus on single-turn dialogue under an offline setting where the entire video is accessible in advance, without explicitly addressing multi-turn dialogue or online streaming video scenarios. However, given the growing demand for interactive and real-time applications, extending our framework to multi-turn interactions and online streaming video understanding represents an important direction for future work.

\subsection{Broader Impacts}
We propose AdaInfoSelector, a novel training-free adaptive token compression framework for video understanding. AdaInfoSelector is designed to reduce the massive number of visual tokens, thereby mitigating the computational burden of Video LLMs during LLM forwarding. For a comprehensive evaluation, we assess our method on multiple representative Video LLMs, including Qwen2.5-VL~\cite{bai2025qwen25vltechnicalreport} and Qwen3-VL~\cite{bai2025qwen3vltechnicalreport}, across four general video benchmarks. In short, our visual compression framework not only adaptively selects important tokens based on video content, but also dynamically determines the overall token budget according to the video's information density.